\documentclass[pdflatex,sn-nature]{sn-jnl}
\setcitestyle{super,comma,open={},close={}}

\usepackage{graphicx}%
\usepackage{multirow}%
\usepackage{amsmath,amssymb,amsfonts}%
\usepackage{amsthm}%
\usepackage{mathrsfs}%
\usepackage[title]{appendix}%
\usepackage{xcolor}%
\usepackage{textcomp}%
\usepackage{manyfoot}%
\usepackage{booktabs}%
\usepackage{longtable}
\usepackage{array}
\usepackage{algorithm}%
\usepackage{algorithmicx}%
\usepackage{algpseudocode}%
\usepackage{listings}%
\usepackage{float}
\usepackage{times}
\usepackage[normalem]{ulem}
\usepackage{tabularx}
\usepackage{bm}
\usepackage{placeins}

\usepackage{xcolor}
\usepackage[normalem]{ulem}

\usepackage{caption}
\usepackage{ragged2e} 
\usepackage{xcolor}
\newcolumntype{Y}{>{\RaggedRight\arraybackslash}X} % define Y as a ragged X :contentReference[oaicite:2]{index=2}
\theoremstyle{thmstyleone}%
\theoremstyle{thmstyletwo}%

\theoremstyle{thmstylethree}%
\newtheorem{definition}{Definition}%

\begin{document}
%Parameter update in post-trained large language models could have power-law decayed spectrum under Hadamard division
%Parameter update in post-trained large language models could be numerically low-rank under Hadamard division
\title[Post-training LLMs could have parameter updates with power-law decayed spectra under Hadamard division
]{Post-training LLMs could have parameter updates with power-law decayed spectra under Hadamard division}


\author[1,4]{\fnm{Qiushi} \sur{Huang}}\email{qiushi.huang.cs@gmail.com}\equalcont{These authors contributed equally to this work.}

\author*[1,2,3]{\fnm{Yu} \sur{Zhang}}\email{yu.zhang.ust@gmail.com}
\equalcont{These authors contributed equally to this work.}

\author[1]{\fnm{Yang} \sur{Chen}}\email{cheny2023@mail.sustech.edu.cn}

\author[1,5]{\fnm{Shuhao} \sur{Chen}}\email{shuhochen@gmail.com}

\author[1]{\fnm{Haonan} \sur{Hu}}\email{huhn2020@mail.sustech.edu.cn}

\author[1,5]{\fnm{Yunhao} \sur{Gou}}\email{ygou@connect.ust.hk}

%\author[1]{\fnm{Shuaidi} \sur{Wang}}\email{12432703@mail.sustech.edu.cn}

% \author[4]{\fnm{Zhikang} \sur{Chen}}\email{zhikang.chen@eng.ox.ac.uk}

% \author[4]{\fnm{Tingting} \sur{Zhu}}\email{tingting.zhu@eng.ox.ac.uk}

\author[6]{\fnm{Bo} \sur{Wu}}\email{bowu@mit.edu}

\author[7]{\fnm{Tom} \sur{Ko}}\email{tomkocse@gmail.com}

\author[8]{\fnm{Yuhua} \sur{Qian}}\email{jinchengqyh@126.com}

\author[4]{\fnm{Lilian} \sur{Tang}}\email{h.tang@surrey.ac.uk}

\author*[9]{\fnm{Qiang} \sur{Yang}}\email{profqiang.yang@polyu.edu.hk}

\affil[1]{\orgdiv{Department of Computer Science and Engineering}, 
\orgname{Southern University of Science and Technology}, \orgaddress{
%\street{Street}, 
\city{Shenzhen}, \postcode{518055}, \state{Guangdong}, 
\country{China}}}

\affil[2]{\orgdiv{School of Artificial Intelligence}, 
\orgname{Southern University of Science and Technology}, \orgaddress{
%\street{Street}, 
\city{Shenzhen}, \postcode{518055}, \state{Guangdong}, 
\country{China}}}

\affil[3]{\orgdiv{Research Institute of Trustworthy Autonomous Systems}, 
\orgname{Southern University of Science and Technology}, \orgaddress{
%\street{Street}, 
\city{Shenzhen}, \postcode{518055}, \state{Guangdong}, 
\country{China}}}

\affil[4]{\orgdiv{Computer Science Research Center, School of Computer Science and Electronic Engineering}, \orgname{University of Surrey}, \orgaddress{
%\street{Street},
\city{Guildford}, %\postcode{10587},
\state{Surrey GU2 7XH}, \country{United Kingdom}}}

\affil[5]{\orgdiv{Department of Computer Science and Engineering}, \orgname{Hong Kong University of Science and Technology}, 
\orgaddress{
%\street{Street}, 
\city{Hong Kong}, %\postcode{610101}, \state{State}, 
\country{China}}}

\affil[6]{%\orgdiv{Department},
\orgname{MIT-IBM Watson AI Lab}, 
\orgaddress{
\street{314 Main Street}, 
\city{Cambridge}, \postcode{02142}, 
\state{MA}, \country{USA}}}

\affil[7]
{%\orgdiv{Department},
\orgname{Shenzhen Loop Area Institute}, \orgaddress{
%\street{Street}, 
\city{Shenzhen}, \postcode{518055}, \state{Guangdong}, 
\country{China}}}

\affil[8]{\orgdiv{Institute of Big Data Science and Industry, Key Laboratory of Evolutionary Science Intelligence of Shanxi Province}, \orgname{Shanxi University}, \orgaddress{\city{Taiyuan}, \country{China}}}

\affil[9]{\orgdiv{Department of Data Science and Artificial Intelligence}, \orgname{The Hong Kong Polytechnic University}, \orgaddress{\city{Hong Kong}, \country{China}}}


\abstract{

Large language models (LLMs) have demonstrated strong performance across diverse tasks. A typical training process of LLMs includes pre-training and post-training, where full fine-tuning parameters in pre-trained LLMs during post-training incurs substantial computational costs.
To reduce the costs, parameter-efficient fine-tuning methods such as low-rank adaptation represent parameter updates with low-rank matrices.
% representative parameter-efficient fine-tuning methods reduce computational costs via low-rank assumption on parameter update, defined as parameter difference between post-trained and pre-trained LLMs. 
However, whether this representation captures the structure of parameter updates in released post-trained LLMs remains underexplored.
% However, such assumption is not validated for LLMs, making suitable form of parameter updates underexplored. 
By examining 182,746 modules across 42 pairs of pre-trained and post-trained LLMs, here we show that the parameter updates are of high rank and that Hadamard division between parameter update and  elementwise power of pre-trained parameters possesses power-law decayed spectra with large decaying exponents, % around or above 3 when the degree of power is larger than 1, 
implying the structure of low numerical rank. Built on this finding, we introduce HaFT, which formulates parameter updates as Hadamard product between the power of pre-trained parameters and learnable low-rank matrices. On several benchmarks, HaFT matches or exceeds the performance of full fine-tuning  while reducing peak GPU memory usage by 67.13\%--79.95\%. Under memory-constrained settings, HaFT achieves training throughput up to 46.14$\times$ higher than full fine-tuning.
% the best training throughput of HaFT achieves 5.87--9.54$\times$ speedup. 
This work helps build a more sustainable and energy-efficient post-training process for LLMs by optimizing the performance-cost trade-off.

}




\maketitle

% \section{Introduction}\label{sec1}

%%%%%%paragraph 1: introduce LLM, pre-training, and post-training

Large Language Models (LLMs) such as GPT series~\cite{GPT3.5, gpt4} and Llama series~\cite{llama2,llama3} %have shown impressive abilities in text-based tasks. 
have shown remarkable capability in understanding and generating human language.
% As a consequence, they have been widely used by human to help complete everyday tasks such as email drafting, meeting notes summarization, chatbots, writing code, mathematical problem solving, translation between different languages, document retrieval, grammar and writing suggestions, synthetic data generation, and so on. 
These advances have enabled their widespread use across scientific and everyday use, supporting tasks such as writing assistance, summarization, information retrieval, reasoning, coding, multilingual translation, planning, tool invocation, acting in interactive environments, and agentic workflow~\citep{yao2023react, xi2023rise,miao2026paper2agent}. %For example, LLM-based agents can turn research papers and their associated code into interactive systems that execute scientific workflows\cite{miao2026paper2agent}. 
%Beyond conventional downstream tasks, post-trained LLMs increasingly serve as the backbone of agentic AI systems that plan, invoke tools, and act in interactive environments \citep{yao2023react, xi2023rise}.
To train such a well-performing LLM, the training process usually consists of two main processes, including pre-training and post-training~\cite{post_training_survey}. The pre-training process is usually conducted on a huge amount of text corpus via the next-token prediction loss, which is to maximize the probability of the occurrence of the next token based on previous content, to make LLMs possess good abilities for text understanding and generation. Then during the post-training process, LLMs are further trained by different techniques such as supervised fine-tuning~\cite{mistral-7B} and reinforcement learning from human feedback or verifiable reward~\cite{GPT3.5, deepseek-r1} to make them align well with human preferences or perform well on downstream tasks. Compared with the pre-training process, the post-training process is more important to users since users could conduct post-training on pre-trained LLMs to build their own models. For example, task-specific adaptation during post-training can enable LLMs to serve as experimental optimizers in scientific discovery such as  chemistry and materials research~\cite{rankovic2026gollum}.

In the post-training process, a typical way is to update all the parameters in an LLM, which is also known as full fine-tuning. 
% Though effective, full fine-tuning could incur extensive computational and energy costs since the number of parameters to be updated in the LLM is huge (from billions to hundreds of billions).
Though effective, full fine-tuning entails substantial computational and energy costs, as it requires updating billions to hundreds of billions of parameters, thereby increasing carbon emissions.
Moreover, in resource-limited scenarios such as edge devices (e.g., smartphones), full fine-tuning is even computationally prohibited. To reduce the need for extensive computational resources in full fine-tuning, parameter-efficient fine-tuning~\cite{prompt-tuning,adapters,lora,dora,hira}, which only updates a smaller number of model parameters, has been proposed. 
% Among all the parameter-efficient fine-tuning techniques, low-rank adaptation \cite{lora}, which models the parameter update of each module in an LLM (such as query, key, and value matrices in attention layers and parameter matrices in feedforward layers) as a product of two matrices with smaller size or equivalently two low-rank matrices, receives much attention since it is usually more effective than other techniques such as prompt learning \cite{prompt-tuning} and does not require to change the architecture of large language models as did by other techniques such as adapters \cite{adapters}.
Among parameter-efficient fine-tuning methods, low-rank adaptation~\cite{lora} has attracted considerable attention. It assumes that the parameter update in each module (e.g., the query, key, and value matrices in attention layers and the weight matrices in feedforward layers) of an LLM is low-rank, where the parameter update is defined as the parameter difference in the form of matrices between that module of the post-trained and pre-trained LLMs. 
A low-rank parameter update implies that the parameter update matrix contains much redundancy in that many of its columns can be reconstructed by combining other columns. 
%It assumes that the parameter update in each module (e.g., the query, key, and value matrices in attention layers and the weight matrices in feedforward layers) of an LLM, which is defined as the parameter difference between that module of the post-trained and pre-trained LLMs, is low-rank, which implies that the parameter update matrix could be modeled as the product of two matrices with smaller sizes. 
This approach is generally more effective than parameter-efficient alternatives such as prompt learning~\cite{prompt-tuning}, while avoiding architectural modifications required by adapter methods~\cite{adapters}.
% Although low-rank adaptation is more efficient than full fine-tuning, its performance is usually inferior to that of full fine-tuning. Hence, we wonder whether there exists a parameter-efficient fine-tuning technique that is as effective as full fine-tuning in post-training process.
Though being  more efficient than full fine-tuning, the low-rank assumption on the parameter update is not validated on LLMs, making the suitable form of the parameter updates for parameter-efficient fine-tuning in LLMs underexplored.
%Although low-rank adaptation offers improved efficiency over full fine-tuning, it typically yields inferior performance. This prompts a question: what is a suitable formulation for parameter update in parameter-efficient fine-tuning? %whether a parameter-efficient fine-tuning approach can attain comparable effectiveness to full fine-tuning during post-training.

To study this question, we examine the parameter update of 182,746 modules in 42 pairs of pre-trained LLMs and their corresponding post-trained ones released between year 2022 and 2026, covering mainstream series of open-source LLMs such as  Llama~\cite{llama2,llama3} by Meta, Gemma~\cite{gemma3} by Google, Bloom~\cite{bloom} by BigScience, Mistral~\cite{mistral-7B} by Mistral AI, Qwen~\cite{qwen2,qwen3,qwen3.5} by Alibaba, and DeepSeek~\cite{deepseek-r1} by DeepSeek, with the model size ranging from 560M to 405B and different architectures (i.e., dense Transformer, mixture of experts, and diffusion language model). Based on our analysis, we have two interesting observations. First, the parameter update of each module has a large rank. This observation violates the low-rank assumption of low-rank adaptation, which could be one reason why low-rank adaptation does not work well in some cases. Second, the Hadamard division between the parameter update of each module in the post-trained LLM and elementwise power of the corresponding parameter in the pre-trained LLM usually has a power-law decayed spectrum with decaying exponents around or larger than 3 when the degree of power is larger than 1. %\rev{**should we say something like $k>1$?}

The significance of a power-law decaying spectrum in the second observation lies in that it reveals an intrinsic structure of the Hadamard division. Specifically, rather than being uniformly informative across all directions, the Hadamard division concentrates most of its energy in a small number of leading spectral components, while the remaining components decay rapidly and contribute comparatively little. This heavy-tailed spectral profile implies that the Hadamard division has a low numerical rank as we proved, making it well approximated by a low-dimensional subspace without substantial loss of information. Such property is particularly consequential for downstream adaptation of LLMs, as it suggests that the essential information relevant to a target task may be captured by a compact spectral subspace, thereby motivating parameter- and computation-efficient fine-tuning strategies that operate on this dominant subspace rather than on the full parameter space.

%making them have a small numerical rank (usually less than 100). A matrix whose singular values decay according to a power law is characterized by a spectrum in which the singular values decrease steadily but gradually, with a long tail of small yet non-negligble values rather than a sharp cutoff. This means the matrix is approximately low-rank in practice: a relatively small number of dominant singular values capture most of its spectral energy, so low-rank approximations can be very effective, though the residual error shrinks only polynomially as more components are retained rather than vanishing abruptly. The rate of decay acts as a compact measure of the matrix's effective complexity, with slower decay indicating a richer, more spread-out spectrum and faster decay indicating stronger concentration into a few directions. Because the tail is heavy, truncated representations remain informative across a range of ranks, which makes such matrices well suited to compression, randomized subspace methods, and dimension reduction. The gradual spectral falloff also tends to reflect structured, correlated data, so the decay profile often carries meaningful information about the underlying generative process or the role of the matrix within a larger model.\footnote{***}

Motivated by this observation, we introduce a new parameter-efficient fine-tuning method called Hadamard Fine-Tuning (HaFT) that explicitly exploits the power-law decayed spectral structure to achieve efficient adaptation of LLMs. 
The HaFT method models the parameter update in each module of a post-trained LLM as Hadamard product between elementwise power of parameters in the corresponding pre-trained LLM and a learnable low-rank parameter matrix. Experiments on several benchmark tasks show that HaFT achieves comparable or better performance than full fine-tuning. On those benchmarks, HaFT reduces peak GPU memory usage by $67.13\%$--$79.95\%$ relative to full fine-tuning. Under the memory-limited settings, HaFT achieves training throughput up to $46.14\times$ higher than full fine-tuning. %\footnote{***Numbers added here.}

%this work provides a detailed analysis of rank updates following the post-trained model series, along with an effective low-rank update approach utilizing the Hadamard operation.

%%%%%%paragraph 2: post-training is resource-extensive, making it challenging in low-resource case. introduce PEFT and LoRA as well as "low rank" (i.e., a large matrix can be the product of two small matrices)

\begin{table}[!htpb]
%\caption{test}\label{tab:llms}
\centering
%\begin{center}
\resizebox{\columnwidth}{!}{%
%\begin{tabular}{|p{3cm}|p{4cm}|p{3cm}|}
\begin{tabularx}{1.35\textwidth}{ XXp{1.6cm}p{1.7cm}X
}
\hline
Pre-trained LLM & Post-trained LLM & \#Parameters & Architecture & Post-Training Techniques\\% & Release Time 
\hline
Llama-2-7B & Llama-2-7B-Chat & 7B & Dense & SFT+PPO+RS \\%& July 2023
Llama-2-13B & Llama-2-13B-Chat & 13B & Dense & SFT+PPO+RS \\%& July 2023
Llama-2-70B & Llama-2-70B-Chat & 70B & Dense & SFT+PPO+RS\\% & July 2023
Llama-3-8B & Llama-3-8B-Instruct & 8B & Dense & SFT+PPO+DPO+RS \\%& April 2024 
Llama-3-70B & Llama-3-70B-Instruct & 70B & Dense & SFT+PPO+DPO+RS  \\%& April 2024
Llama-3.1-8B & Llama-3.1-8B-Instruct & 8B & Dense & SFT+DPO+RS \\%& July 2024 
Llama-3.1-70B & Llama-3.1-70B-Instruct & 70B & Dense & SFT+DPO+RS \\%& July 2024
Llama-3.1-405B & Llama-3.1-405B-Instruct & 405B & Dense & SFT+DPO+RS\\% & July 2024
Llama-3.2-1B & Llama-3.2-1B-Instruct & 1B & Dense & SFT+DPO+RS \\%& Sep 2024
Llama-3.2-3B & Llama-3.2-3B-Instruct & 3B & Dense & SFT+DPO+RS \\%& Sep 2024
Llama-4-Scout & Llama-4-Scout-Instruct & 109B & MoE & SFT+Online RL+DPO \\%& April 2025 
Llama-4-Maverick & Llama-4-Maverick-Instruct & 402B & MoE & SFT+Online RL+DPO \\%& April 2025 
\hline
Gemma-3-1B-pt & Gemma-3-1B-it & 1B & Dense & Distillation+RLFT\\% & Mar 2025
Gemma-3-4B-pt & Gemma-3-4B-it & 4B & Dense & Distillation+RLFT\\% & Mar 2025
Gemma-3-12B-pt & Gemma-3-12B-it & 12B & Dense & Distillation+RLFT\\% & Mar 2025
Gemma-3-27B-pt & Gemma-3-27B-it & 27B & Dense & Distillation+RLFT \\%& Mar 2025
Gemma-3n-E2B-pt & Gemma-3n-E2B-it & 5B & Dense & -- \\%& June 2025
Gemma-3n-E4B-pt & Gemma-3n-E4B-it & 8B & Dense & -- \\%& June 2025 
\hline
Bloom-560M & Bloomz-560M & 560M & Dense & SFT \\%& May 2023
%\sout{Bloom-1b1} & Bloomz-1b1 & 1.1B & 350B & SFT & May 2023 \\
Bloom-1B7 & Bloomz-1B7 & 1.7B & Dense & SFT \\%& May 2023
Bloom-3B & Bloomz-3B & 3B & Dense & SFT \\%& May 2023 
Bloom-7B1 & Bloomz-7B1 & 7.1B & Dense & SFT \\%& May 2023
Bloom & Bloomz & 176B & Dense & SFT \\%& May 2023 
\hline
Mistral-7B-v0.1 & Mistral-7B-v0.1-Instruct & 7B & Dense & SFT\\% & Sep 2023
%\sout{Mistral-7B-v0.2} & Mistral-7B-v0.2-Instruct & 7B & - & - & Dec 2023 \\
Mistral-7B-v0.3 & Mistral-7B-v0.3-Instruct & 7B & Dense & --\\% & May 2024
Mistral-Small-24B-2501 & Mistral-Small-24B-Instruct-2501 & 24B & Dense & SFT \\%& Jan 2025
Mixtral-8x7B-v0.1 & Mixtral-8x7B-Instruct-v0.1 & 47B & MoE & SFT+DPO \\%& Dec 2023 
\hline
Qwen2.5-7B & Qwen2.5-7B-Instruct & 7.6B & Dense & SFT+DPO+GRPO\\% & Sep 2024 
Qwen3-0.6B-Base & Qwen3-0.6B & 0.6B & Dense & Distillation \\%& April 2025 
Qwen3-1.7B-Base & Qwen3-1.7B & 1.7B & Dense & Distillation \\%& April 2025
Qwen3-4B-Base & Qwen3-4B & 4B & Dense & Distillation \\%& April 2025 
Qwen3-8B-Base & Qwen3-8B & 8B & Dense & Distillation \\%& April 2025
Qwen3-14B-Base & Qwen3-14B & 14B & Dense & Distillation\\% & April 2025 
Qwen3-30B-A3B-Base & Qwen3-30B-A3B & 30.5B & MoE & Distillation\\% & April 2025 
Qwen3.5-9B-Base & Qwen3.5-9B & 9B & Dense & -- \\
Qwen3.5-35B-A3B-Base & Qwen3.5-35B-A3B & 35B & MoE & -- \\
\hline
Qwen3-8B-Base & DeepSeek-R1-0528-Qwen3-8B & 8B & Dense & Distillation\\% & May 2025
Llama3.1-8B & DeepSeek-R1-Distill-Llama-8B & 8B & Dense & Distillation \\%& Jan 2025
DeepSeek-V2-Lite & DeepSeek-V2-Lite-Chat & 16B & MoE & SFT \\%& May 2024 
%DeepSeek-V4-Flash-Base & DeepSeek-V4-Flash & 284B & MoE & SFT+GRPO+OPD & Apr 2026\\
%Deepseek-V3-Base & Deepseek-V3 & 671B & 14.8T & SFT+GRPO & Dec 2024 \\
%Deepseek-V3-Base & DeepSeek-R1-Zero & 671B & 14.8T & GRPO & Jan 2025 \\
%Deepseek-V3-Base & DeepSeek-R1 & 671B & 14.8T & SFT+GRPO & Jan 2025 \\ 
\hline
Hunyuan-A52B-Pretrain & Hunyuan-A52B-Instruct & 389B & MoE & SFT+DPO \\%& Nov 2024
ERNIE-4.5-300B-A47B-Base & ERNIE-4.5-300B-A47B & 300B & MoE & SFT+PPO+UPO \\%& June 2025
%Kimi? & ? & 1T & ? & ? & ?\\
\hline
LLaDA-8B-Base & LLaDA-8B-Instruct & 8B & Diffusion & SFT \\%& Feb 2025
%post-trained tokens: 4.5M pair
\hline
\end{tabularx}%
}
%\end{center}
\caption{{\bf Overview of 42 pairs of mainstream open-source LLMs.} We list their model names, number of parameters, architectures, and post-training techniques. `--' indicates that the corresponding detail is not released. For several pairs of multimodal models, including Llama-4-Scout, Llama-4-Maverick, Gemma-3-4B, Gemma-3-12B, Gemma-3-27B, Gemma-3n-E2B, Gemma-3n-E4B, Qwen3.5-9B, and Qwen3.5-35B-A3B, we only analyze parameter updates in the language backbone.\\%including pre- and post-trained models, the number of parameters, token usage for pre-training, and post-training approaches. 
%Among all the models, xxx takes the architecture of mixture of experts, LLaDA takes the architecture of diffusion language model, and others take the dense architecture.\\
%For the number of tokens used for post-training, only some large language models report this information, for example, xxx, and 4.5M pair of instructions and responses for LLaDA-8B-Instruct.\\
Key abbreviations include the following: MoE, the architecture of mixture of experts; DPO~\cite{dpo}, a reinforcement learning technique that aligns models with human preferences through direct preference optimization; PPO~\cite{PPO}, a reinforcement learning technique that optimizes policy updates with a clipped objective to ensure stable training; GRPO~\cite{GRPO}, a reinforcement learning technique that improves PPO by introducing group-based reward normalization and variance reduction; UPO~\cite{ernie2025technicalreport}, a reinforcement learning technique that unifies preference optimization with policy regularization for efficient alignment; SFT~\cite{sft1}, a supervised fine-tuning technique that trains models on human-written or curated instruction data; RLFT~\cite{gemma3}, a reinforcement learning fine-tuning method that combines preference optimization with supervised objectives for stable convergence; RS~\cite{llama3}, a rejection sampling method used to filter responses based on reward or preference scores before fine-tuning.}
% \caption{Overview of 42 pairs of mainstream open-source large language models, including the pre-trained model used, the post-trained model used, the number of parameters, the number of tokens used for pre-training, post-training approach, and release time. Here DPO, PPO, and GRPO denotes reinforcement learning algorithms published in \cite{}, respectively, `SFT' stands for supervised fine-tuning, `RLFT' is for reinforcement learning fine-tuning, `RS' is for xxx,  `ORL' stands for online reinforcement learning. For the number of tokens used for post-training, only some large language models report this information, for example, xxx. Among all the models, xxx takes the architecture of mixture of experts. Moreover, LLaDA takes the diffusion strategy for language generation while others take the autoregressive strategy.}
\label{tab:llms}
\end{table}

\section*{Power-Law Decayed Spectrum under Hadamard Division}\label{sec2}
% Introduction of W_pre, W_post
%Building on the low-rank observations from parameter-efficient fine-tuning methods such as low-rank adaptation, we investigate the structural properties of the parameter update matrix $\Delta W$ under the Hadamard division operation.

To investigate the relationship between pre-training and post-training LLMs, we conduct analysis on the parameter update over 42 pairs of open-source pre-trained LLMs and their post-trained counterparts released from year 2022 to 2026. Those LLMs evaluated cover representative families including Llama~\cite{llama2, llama3}, Mistral~\cite{mistral-7B}, Bloom~\cite{bloom}, Gemma~\cite{gemma3}, Qwen~\cite{qwen2,qwen3,qwen3.5}, and DeepSeek~\cite{deepseek-r1}, as well as emerging models such as Hunyuan~\cite{sun2024hunyuan}, ERNIE~\cite{ernie2025technicalreport}, and diffusion LLM (e.g., LLaDA~\cite{LLaDA25}). As summarized in Table \ref{tab:llms}, %\footnote{***check the post-training column of the two Qwen3.5 LLMs // Not found, possibly GSPO (asked a friend), but not official confirmed.} 
the evaluated LLMs span multiple orders of magnitude in parameter scale (e.g., 560M to 405B), diverse architectures (e.g., dense Transformers, mixture of experts, and diffusion language models), 
and post-training approaches (e.g., supervised fine-tuning and reinforcement learning techniques). 
We study the parameter update for different modules in those LLMs, where the modules under investigation of different LLMs are listed in Table \ref{tab:module-order-fig1-fig2}. %Modules with no parameter or only vectorized parameters are excluded, since the spectra of such parameter updates contain only 0 or 1 singular value, resulting in no spectral decay. %\rev{%For multimodal LLMs, we restrict the analysis to the language backbone and exclude non-text components, including vision and audio modules and cross-modal projections. 
%We also exclude the token embedding module and output projection module for logit estimation  since xxx. %The embedding matrix stores one vector per vocabulary token, and the output projection maps each hidden state to one logit per vocabulary token.} 

\begin{figure}[!htpb]
\vskip -0.2in
\centering
\includegraphics[width=\linewidth]{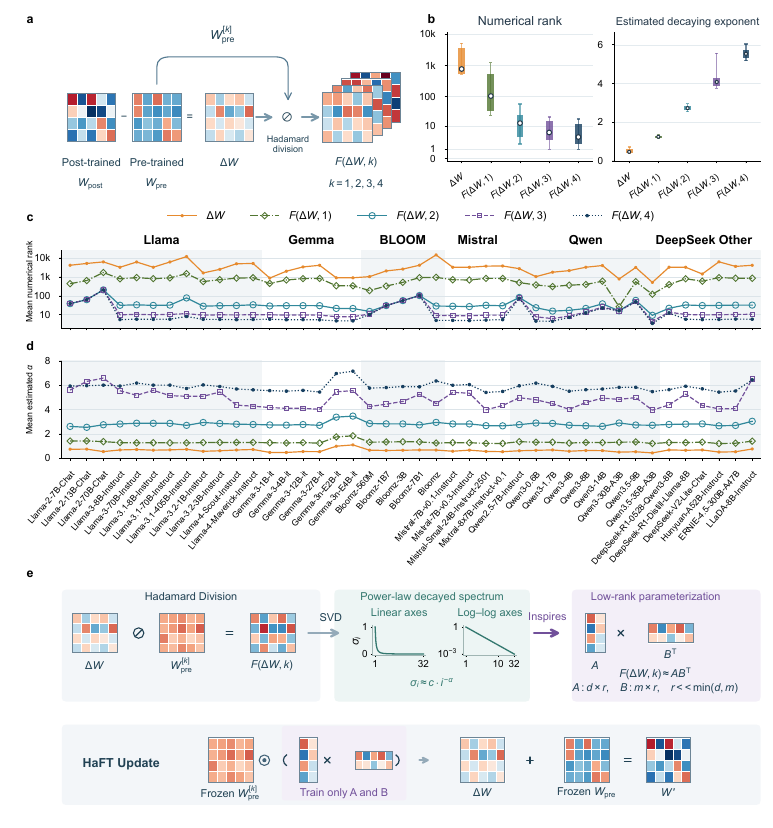}
    % \caption{Rank analysis of post-training weight matrices in forty large language models, highlighting low-rank patterns in $\Delta W \oslash W_{\text{pre}}^k$.}
    % \caption{
    % {\bf xxx} a.
    % b. 
    % c. 
    % d. 
    % e. 
    % % Comparison of numerical ranks of $ W_{\text{post}}$, $ \Delta W $, and $F(\Delta W,k)$ ($1\le k\le 4$) for all the modules in all the LLMs. The numerical ranks of $W_{\text{post}}$ and $\Delta W$ are almost the same for all the modules in all the LLMs and hence we use a curve with multiple colors to represent them. %where $\operatorname{nrank(\cdot)}$ denotes the numerical rank of a matrix.
    % % While $ W_{\text{post}} $ and $ \Delta W $ exhibit high numerical ranks, Hadamard division could systematically reduce the numerical rank in $F(\Delta W,k)$, highlighting the potential to simplify the parameter update of post-training while preserving essential information from full fine-tuning.
    % }
    \caption{\textbf{Distributions of numerical rank and estimated decaying exponent for parameter updates in modules of 42 pairs of LLMs as well as the parameter update in HaFT.} \textbf{a,} For each paired module in LLMs, the parameter update $\Delta W = W_{\mathrm{post}} - W_{\mathrm{pre}}$ is transformed by the Hadamard division to obtain $F(\Delta W,k)$. % where $[k]$ denotes an elementwise power and $k \in \{1,2,3,4\}$.
    \textbf{b,} The distribution of numerical ranks (left) and estimated decaying exponents (right) for $\Delta W$ and $F(\Delta W,k)$ for 91,373 pairs of modules from 42 pairs of LLMs. Each open circle marks the median corresponding to the 50th percentile. The thin bar spans the 10th--90th percentiles, while thick bar span the 25th--75th percentiles. 
    \textbf{c,} We report mean numerical ranks of $\Delta W$ and $F(\Delta W,k)$ across different modules for each LLM pair. \textbf{d,} Mean estimated decay exponents $\alpha$ of $\Delta W$ and $F(\Delta W,k)$ across modules for each LLM pair are reported. The horizontal axis shared by \textbf{c} and \textbf{d} lists the post-trained LLMs in Table~\ref{tab:llms}. \textbf{e,} The HaFT method is illustrated. The observed spectral decay motivates approximating the transformed parameter update by a product of low-rank matrices $AB^{T}$. HaFT multiplies this product elementwise by $W_{\mathrm{pre}}^{[k]}$ to construct the parameter update, which is then added to the frozen pre-trained parameters. SVD denotes singular value decomposition.}
\label{fig:rank_alpha_analysis}
\end{figure}

For clear presentation, we use a module in an LLM for illustration and denote the parameter matrix of the module in the pre-trained LLM and the corresponding post-trained LLM by $W_{\text{pre}}\in \mathbb{R}^{d\times m}$ and $W_{\text{post}} \in \mathbb{R}^{d\times m}$, respectively. Then the parameter update induced by post-training is quantified as $\Delta W = W_{\text{post}} - W_{\text{pre}}$. Fig.~\ref{fig:rank_alpha_analysis}c shows the mean numerical rank of $\Delta W$ across modules in each LLM is very high, and Fig. \ref{fig:rank_analysis} shows that the numerical ranks of $\Delta W$'s in all modules of all LLMs %matches those of $W_{\text{post}}$, % and $W_{\text{pre}}$, where the curve of $W_{\text{pre}}$ is omitted in those figures for clear illustration since it totally overlaps with that of $W_{\text{post}}$, 
are usually very high with exceptions in a limited number of modules in some LLMs (e.g., Llama-4-Scout-Instruct, Gemma-3n-E2B-it, and Gemma-3n-E4B-it). As defined in Definition \ref{def_numerical_rank}, the numerical rank of a matrix is smaller than its rank, and therefore in most cases $\Delta W$ is of high rank.  Consequently, the low-rank assumption on parameter update $\Delta W$ made by the low-rank adaptation method~\cite{lora} and its variants does not hold for most modules in those LLMs.%these $\Delta W$'s, making the low-rank assumption on parameter update $\Delta W$ invalid on those LLMs. 

To identify latent structure in the parameter update $\Delta W$, we analyze a function of $\Delta W$ as $F(\Delta W, k) = \Delta W \oslash W_{\text{pre}}^{[k]}$, where $\oslash$ denotes the Hadamard division or equivalently elementwise division and $W_{\text{pre}}^{[k]}$ denotes the elementwise power of $W_{\text{pre}}$ with exponent $k$. The Hadamard division operation in $F(\Delta W, k)$ can be viewed as a normalization to compute the relative magnitude of parameter updates with respect to the pre-trained parameters. %, providing a perspective for uncovering patterns in $\Delta W$. % that absolute values obscure. 
We analyze the numerical rank of $F(\Delta W, k)$ for $0\le k\le 4$ since for $k > 4$, the numerical instability arises due to the overflow or underflow issue in computing $W_{\text{pre}}^{[k]}$. 
According to Fig.~\ref{fig:rank_alpha_analysis}c that records the mean numerical rank across modules of each LLM, we can see that in almost  all cases, the mean numerical rank of $F(\Delta W, 1)$ is lower than that of $\Delta W$, which is equivalent to $F(\Delta W, 0)$, showing that the relative magnitude in $F(\Delta W, 1)$ could have a numerical rank lower than the absolute value in $\Delta W$. 
When $k$ increases within range $[2,4]$, the mean numerical rank of $F(\Delta W, k)$ tends to decrease, showing that the nonlinear normalization $W_{\text{pre}}^{[k]}$ in $F(\Delta W, k)$ is important for identifying the latent structure in $\Delta W$. According to Fig.~\ref{fig:rank_alpha_analysis}b that records  the distribution of numerical ranks of for $F(\Delta W, k)$ ($1\le k\le 4$) for all modules in all LLMs in terms of percentiles, the median is about 682 for $F(\Delta W,1)$ and falls to about 31, 10, and 6 for $k=2,3,4$, respectively, showing similar trends. Moreover, in Supplementary Fig. 1 that shows numerical ranks of all modules in each LLM, we can observe similar phenomena.

To understand the origin of the phenomenon of low numerical rank in $F(\Delta W, k)$ $(2\le k\le 4)$, we examine its spectrum consisting of singular values and find that the logarithm of the $i$-th largest singular value $\sigma_i$ is negatively proportional to the logarithm of the index $i$, implying that singular values of $F(\Delta W, k)$ follow a power-law decaying as $\sigma_i \approx c \cdot i^{-\alpha}$, where $c>0$ is a constant for $F(\Delta W, k)$ to control the overall scale of the spectrum and $\alpha>0$ denotes the decaying exponent to control how quickly the singular values decrease. To estimate the decaying exponent, we minimize the $\ell_1$ error between the logarithms of the observed singular values and their power-law estimates.  
According to Fig.~\ref{fig:rank_alpha_analysis}d that records the mean estimated decaying exponents across modules for each LLM, we can see that the mean estimated decaying exponent becomes larger when $k$ increases. Specifically, for $\Delta W$ that  corresponds to $k=0$, the mean estimated decaying exponent is usually below 1, while for $k=1$, the mean estimated decaying exponent tends to increase to around 1. When $k$ becomes 2, the mean estimated decaying exponent becomes around 3, which shows a significant gap over that for $k=0$ and $1$, and for $k=4$ the mean estimated decaying exponent reaches 7.15. According to the distribution of the estimated decaying exponent in all modules of all LLMs as shown in Fig.~\ref{fig:rank_alpha_analysis}b, its 90th percentile is 5.56 for $k=3$ and 6.04 for $k=4$, showing the fast decay in the spectra. In Supplementary Fig.~2, we show the estimated decaying exponents in different modules of all LLMs and also observe the increasing trend when $k$ becomes larger.

According to our analysis on the relation between the decaying exponent and the numerical rank, a larger decaying exponent indicates a smaller numerical rank, which could explain the phenomenon of low (mean) numerical rank observed in Fig. \ref{fig:rank_alpha_analysis}c and Fig. \ref{fig:rank_analysis}. 
%Moreover, we analyze the relation between the decaying exponent and the effective rank~\cite{erank}, which is defined in Definition \ref{def_effective_rank}, of $F(\Delta W, k)$ in the `Methods' section, and obtained similar results. 
%Fig. \ref{fig:alpha_analysis} shows that $\alpha$ increases with $k$ (specifically $\alpha > 3$ when $k > 1$). Since a larger $\alpha$ corresponds to a smaller numerical rank as shown in the supplementary material, this explains the observations in Fig. \ref{fig:rank_analysis}. Similar results hold for the effective rank \cite{erank}. 
This consistent power-law decaying structure of the spectrum in $F(\Delta W, k)$ across modules, LLMs, and post-training methods suggests a general structural property between pre-trained and post-trained LLMs.

\section*{Analysis}
% Average rank pattern in different series of models?
% Compare the rank pattern on (different post-training approaches) SFT only, SFT+DPO, SFT+DPO, SFT+PPO+RS
% Compare the rank pattern on different pre-training tokens
% Compare the rank pattern on different parametric sizes?  

According to the aforementioned observations, we can have 
\begin{equation}
\Delta W=W_{\text{post}}-W_{\text{pre}}= W_{\text{pre}}^{[k]}\odot M_k\ (2\le k\le 4),\label{post_pre_relationship}
\end{equation}
where for notational simplicity we use $M_k$ to denote $F(\Delta W,k)$ and the Hadamard product $\odot$ is defined as the elementwise product between two matrices. Here $M_k\in\mathbb{R}^{d\times m}$ could have a power-law decayed spectrum and its numerical rank, denoted by $r_k$, is low, satisfying $r_k\ll \min(d,m)$. 
According to Eq. \eqref{post_pre_relationship}, it is easy to see that \(W_{\text{post}}-W_{\text{pre}}\) is an elementwise-scaled version of \(M_k\), where each entry in \(M_k\) is multiplied by the corresponding entry in \(W_{\text{pre}}^{[k]}\). 
Such elementwise scaling can increase the matrix rank and consequently, a compact representation of $M_k$ can produce a high-rank parameter update after the scaling. 
This could explain how the two empirical observations, i.e., high-rank parameter updates and low-numerical-rank Hadamard division, can coexist. 
%In this sense, \(W_{\text{post}}\) can be viewed as a structured perturbation of \(W_{\text{pre}}\), with \(M_k\) capturing global patterns and \(W_{\text{pre}}^{[k]}\) introducing elementwise scaling. 
%When $k\ge 2$, $W_{\text{post}}$ is a nonlinear polynomial function of $W_{\text{pre}}$, which could have a greater expressive capacity than the cases that $k$ equals 0 or 1, which corresponds to linear functions of $W_{\text{pre}}$. 
For a fixed $M_k$, Eq. (\ref{post_pre_relationship}) introduces an elementwise polynomial dependence on $W_{\text{pre}}$ of degree $k$. In this sense, $k \ge 2$ provides a nonlinear parameterization, while $k = 0$ or $1$ yields an affine or linear dependence on $W_{\text{pre}}$. 
This could be one reason that $F(\Delta W,k)$ $(k\ge 2)$ exhibits a low-numerical-rank structure but $F(\Delta W,1)$ still has a higher numerical rank.

The singular values of a matrix describe its strengths along the directions of singular vectors. A rapidly decaying spectrum means that a few directions capture most of the strength of the matrix, while the remaining directions contribute progressively less. 
% For $M_k$, the observed power-law pattern can be expressed as
% \begin{equation}
%     \sigma_i \approx c\,i^{-\alpha},
%     \label{eq:analysis_power_law}
% \end{equation}
% where $\sigma_i$ is the $i$-th largest singular value, 
For the power-law decayed spectrum in the Hadamard division, i.e., $\sigma_i \approx c \cdot i^{-\alpha}$, $c$ approximates $\sigma_1$, while $\sigma_i/\sigma_1\approx i^{-\alpha}$ describes the relative strength of subsequent directions. A larger $\alpha$ means that singular vectors weaken more rapidly. Thus, $c$ describes the magnitude of the spectrum, while $\alpha$ describes the concentration and the potential for low-rank approximation.

This concentration provides a quantitative basis for the low-rank approximation. If $M_{k,r}$ retains the $r$ leading singular values of $M_k$ as well as the corresponding singular vectors, its squared approximation error is
$\|M_k-M_{k,r}\|_F^2
=\sum_{i>r}\sigma_i^2$, where $\|\cdot\|_F$ denotes the  Frobenius norm of a matrix. 
Thus, the quality of the approximation for $M_k$ depends on the singular values that are not included in $M_{k,r}$. Under the power-law decayed spectrum, this squared error is approximately $c^2\sum_{i>r}i^{-2\alpha}$. For a fixed spectral scale $c$, a larger $\alpha$ yields a smaller approximation error at a given rank $r$. The observed spectral decay in Fig.~\ref{fig:rank_alpha_analysis}d therefore supports representing $M_k$ using a small number of leading singular directions. 
As a consequence, the approximation error of the parameter update is also controlled by the excluded singular values as
\begin{equation}
\left\|
        \Delta W-W_{\mathrm{pre}}^{[k]}\odot M_{k,r}
    \right\|_F
    \le
    \left(\max_{i,j}|W_{\mathrm{pre}}^{(i,j)}|\right)^k
    \left(\sum_{i>r}\sigma_i^2\right)^{1/2},
\label{eq:update_approximation_error}
\end{equation}
where $|\cdot|$ denotes the absolute value, $W_{\mathrm{pre}}^{(i,j)}$ denotes the $(i,j)$-th entry of $W_{\mathrm{pre}}$, and the proof is shown in Appendix \ref{sec:appendix_A}. This bound connects the spectral concentration of $M_k$ to the reconstruction quality of the parameter update. Overall, this analysis supports a compact representation of the parameter update in terms of $M_{k,r}$ based on Hadamard operations while allowing the parameter update to retain a high-rank structure, which motivates the proposal of HaFT as shown in the next section. Moreover, some additional analyses on $\Delta W$ are given in Appendix \ref{sec:appendix_B}.

\section*{Hadamard Fine-Tuning}

%The architecture

$M_k$ in Eq.~\eqref{post_pre_relationship} has a power-law decayed spectrum, which implies that only a few leading singular values dominate the spectrum, and hence it can be approximated by a low-rank matrix. Based on this implication, the proposed HaFT method is to mimic the full fine-tuning method but with a smaller number of trainable parameters to not only achieve the parameter efficiency but also possess comparable performance to the full fine-tuning method.

% The architecture used is the Transformer-based LLM.
We consider Transformer-based LLMs. 
For simplicity, we use one module in an LLM for illustration. Here $W_{\text{pre}}$ denotes the pre-trained parameters of this module and is used as the initialization in post-training. Let $W'$ denote the parameters after the post-training by HaFT. Then inspired by Eq.~\eqref{post_pre_relationship}, $W'$ is expected to satisfy that $(W'-W_{\text{pre}})\oslash W_{\text{pre}}^{[k]}$ has a power-law decayed spectrum, which can be approximated by leading singular values. Hence, $W'$ can be formulated as
\begin{equation}
W'=W_{\text{pre}}+ W_{\text{pre}}^{[k]}\odot (USV^T),\label{HaFT_formulation}
\end{equation}
where $U\in\mathbb{R}^{d\times r}$ and $V\in\mathbb{R}^{m\times r}$ denote the left and right singular matrices, respectively, $S=\hat{c}\cdot \operatorname{diag}(1, 2^{-\hat{\alpha}},\ldots, r^{-\hat{\alpha}})$ denotes a diagonal matrix containing power-law decayed singular values based on two learnable variables $\hat{c}$ and $\hat{\alpha}$, the hyperparameter $r$, the rank of $USV^T$, is set to be much smaller than $d$ and $m$ to achieve the parameter efficiency, and the hyperparameter $k$ takes an integral value between 2 and 4. Since $U$ and $V$ are singular matrices, they are orthogonal (i.e., $U^TU=I_r$ and $V^TV=I_r$ with $I_r$ as the identity matrix of size $r\times r$). 
However, such orthogonal constraints could complicate the optimization process and make gradient descent methods not directly applicable. To simplify the optimization process, we introduce two new variables $A$ and $B$ as $A=US^{\frac{1}{2}}\in\mathbb{R}^{d\times r}$ and $B=VS^{\frac{1}{2}}\in\mathbb{R}^{m\times r}$. Then $W'$ is reformulated as
\begin{equation}
W'=W_{\text{pre}}+ W_{\text{pre}}^{[k]}\odot (AB^T),\label{HaFT_formulation_2}
\end{equation}
which is illustrated in Fig.~\ref{fig:rank_alpha_analysis}e. 
We do not pose any constraint on $A$ and $B$, which not only makes the gradient descent methods applicable but also increases the model flexibility to handle the case that diagonal entries in $S$ do not strictly follow the power-law decaying. 
% As $r$ is required to be much smaller than $d$ and $m$ to achieve the parameter efficiency, in experiments we usually set it to be below 100. $k$ is a hyperparameter and takes an integral value between 2 and 4.%Comparing with Eq.~\eqref{post_pre_relationship}, the matrix product $AB$, whose rank is at most $r$, is to mimic $M_k$, which has a low numerical rank.

%Training including initialization

During the post-training process, $A$ and $B$ are learnable variables. The objective function to learn those variables depends on the post-training technique used as illustrated in Table \ref{tab:llms}. 
%These variables have their own constraints. Specifically, $U$ and $V$ are required to be orthogonal, while $\hat{c}$ and $\hat{\alpha}$ are required to be positive so that top-$r$ singular values are positive and power-law decayed. In this case, the resulting objective function becomes a constrained optimization problem, which makes stochastic gradient descent methods not directly applicable. To alleviate this issue, we transform the constraints on $U$ and $V$ to regularizers, which are added to the objective function to minimize the difference between $U^TU$ as well as $V^TV$  and $I_r$. For $\hat{c}$ and $\hat{\alpha}$, we use the reparameterization trick by setting $\hat{c}=\exp\{\tilde{c}\}$ and  $\hat{\alpha}=\exp\{\tilde{\alpha}\}$, where $\tilde{c}$ and $\tilde{\alpha}$ are new variables to optimize without constraints. 
Then we can use gradient descent methods to learn $A$ and $B$. Hence, the number of learnable parameters for this module in HaFT is $(d+m)\cdot r$, which is much smaller than $d\cdot m$ learnable parameters in the full fine-tuning method given that $r$ is much smaller than $d$ and $m$. %To increase the flexibility and optimization easiness, we propose a reformulation of .

%Inference

After the completion of post-training, HaFT computes and merges the parameter update into $W_{\text{pre}}$ to obtain $W'$ via Eq.~\eqref{HaFT_formulation_2}. Hence, HaFT facilitates the inference as efficiently as LLMs and avoids additional storage costs. Compared with other parameter-efficient fine-tuning techniques such as prompt tuning, there is no additional inference latency in HaFT. 
%Moreover, as Eq.~\eqref{HaFT_formulation_2} is to mimic Eq.~\eqref{post_pre_relationship}, HaFT is expected to achieve performance comparable  to the full fine-tuning but with a very smaller number of learnable parameters.
%integrating the update parameters directly into $W_0$ eliminates computational overhead during inference and avoids additional latency. 

% Similar performance, lightweight deployment

%Despite their low rank, the Hadamard-divided matrices retain the essential information of full fine-tuning, achieving performance comparable to or equivalent to traditional full fine-tuning methods. This preservation of critical training dynamics ensures that the model retains its functional capabilities without sacrificing accuracy. Furthermore, the structured low-rank patterns support scalability for iterative training, enabling efficient retraining or adaptation to new tasks without requiring a full retraining process. This also facilitates lightweight deployment, as the reduced computational and storage demands make it feasible to deploy fine-tuned models on edge devices or in distributed systems with limited resources.

\section*{Results}
%We compare HaFT with full fine-tuning and unadapted pre-trained LLMs in three settings, including supervised instruction tuning, reinforcement learning with verifiable rewards, and downstream commonsense reasoning. All three settings use the same six pre-trained LLMs from the Llama, Mistral, and Qwen families, with sizes ranging from 3B to 14B parameters.  %(Fig.~\ref{fig:haft_results}). 
%Within each setting, full fine-tuning (FFT) and HaFT start from the corresponding pre-trained LLM. %Training and evaluation details are provided in Methods.

\begin{figure}[p]
    \centering
    \includegraphics[
        width=\linewidth,
        height=0.82\textheight,
        keepaspectratio
    ]{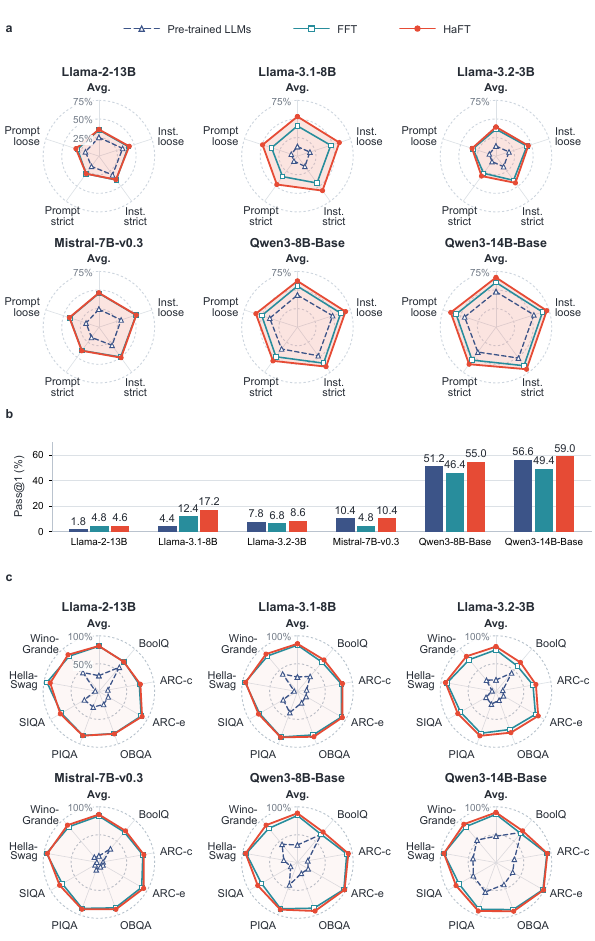}
    \caption{\textbf{Post-training performance across six pre-trained LLMs.}
    \textbf{a,} We report the performance of supervised fine-tuning on the IFEval benchmark in terms of instruction-level (Inst.) and prompt-level accuracies under the loose and strict evaluations as well as their average (Avg.). 
    \textbf{b,}  The performance of reinforcement learning with verifiable  rewards is reported under the $2$-shot setting on the MATH-500 benchmark in terms of the pass@$1$ score. 
    \textbf{c,} We report the accuracies on eight commonsense reasoning benchmarks and their average. In the legend, FFT denotes full fine-tuning.%All radars share a 0--100\% scale, with Avg.\ at the top.
    %Models are grouped by family and ordered by release date within each family, with models released together ordered by size.
    }
    %Colours identify unadapted pre-trained LLMs, full fine-tuning (FFT), and HaFT.
    \label{fig:haft_results}
\end{figure}

\subsection*{HaFT with Supervised Fine-Tuning}

We evaluate the HaFT method under the supervised fine-tuning setting. 
Six pre-trained LLMs (i.e., Llama-2-13B, Llama-3.1-8B, Llama-3.2-3B, Mistral-7B-v0.3, Qwen3-8B-Base, and Qwen3-14B-Base) from the Llama, Mistral, and Qwen families, spanning from 3B to 14B parameters, are post-trained by full fine-tuning and HaFT on an instruction-following corpus and evaluated in a zero-shot way on the IFEval benchmark. We also use the pre-trained LLM without post-training as a baseline.  
%This experiment tests whether the multiplicative low-rank parameterisation in Eq.~\eqref{HaFT_formulation}, motivated by the spectral structure identified in Section~\ref{sec2}, is sufficient to carry the effective parameter update of supervised post-training.

As shown in Fig.~\ref{fig:haft_results}a, %\footnote{***change the order of RL and commonsense reasoning in Fig.~\ref{fig:haft_results} //Changed} 
HaFT achieves the highest IFEval average on all six LLMs, while training only 0.87\%--1.51\% of the parameters of pre-trained LLMs. For example, on Qwen3-14B-Base, HaFT attains an IFEval average of 66.81\%, compared with 60.23\% for full fine-tuning. These results demonstrate the effectiveness of HaFT,  %: the effective update of supervised post-training concentrates in the low-dimensional subspace revealed by Hadamard division, so that 
showing that a rank-32 matrix $AB^T$ modulated by $W_{\text{pre}}^{[2]}$ (corresponding to $k=2$ and $r=32$ in HaFT) suffices to be on par with and even surpass the approach of updating all parameters.

Moreover, the performance improvement of HaFT over full fine-tuning could become larger when the LLM scales up or its version upgrades. Specifically, the relative improvement of HaFT over full fine-tuning in terms of the IFEval average is below 2\% for Mistral-7B-v0.3 (i.e., 1.30\%) and Llama-2-13B (i.e., 1.99\%), and reaches relative improvements between 10.92\% and 31.15\% for Llama-3.1-8B, Qwen3-8B-Base, and Qwen3-14B-Base. A possible reason is that, as the model capacity grows, full fine-tuning becomes more prone to overfit the limited amount of instruction-following data, while HaFT with parameter efficiency retains important update directions and acts with an implicit regularization on model capacity.% to suppress superfluous degrees of freedom.

In terms of more restrictive performance metrics such as the instruction-level strict accuracy and the prompt-level strict accuracy, which require to satisfy some specified constraint, the HaFT method also performs well. 
%The gains also reflect genuine constraint adherence rather than superficial stylistic alignment. Improvements hold under the strict evaluation criteria, which  
For example, on Qwen3-14B-Base, the prompt-level strict accuracy of HaFT is higher than that of full fine-tuning, i.e., 61.55\% vs. 54.71\%. Moreover, the performance improvement of HaFT over full fine-tuning is consistent across the three model families and across both instruction-level and prompt-level strict accuracy, which verifies the effectiveness of the HaFT method.%, in line with the model-agnostic nature of the spectral structure observed in Figs.~\ref{fig:rank_analysis} and \ref{fig:alpha_analysis}.

\subsection*{HaFT with Reinforcement Learning}

% We further evaluate HaFT under reinforcement learning post-training with verifiable rewards (RLVR) on IFEval (Table~\ref{ifeval_rlvr}). The training setup follows that of FFT, including the reward model, KL coefficient and number of optimisation steps. [Once HaFT numbers are filled in: state the headline comparison against FFT in one sentence, then note any model-specific exceptions.] These results indicate that the multiplicative low-rank structure of $\Delta W$ identified in Section~\ref{sec2} holds not only under supervised post-training but also under reinforcement-learning-based post-training, even though the two procedures induce parameter updates through fundamentally different optimisation dynamics.\footnote{***to qiushi: add more content}

We evaluate HaFT for mathematical reasoning under reinforcement learning with verifiable rewards. We use the same six pre-trained LLMs as the previous experiment. %from the Llama, Mistral, and Qwen families with sizes ranging from 3B to 14B parameters. 
We post-train these LLMs with full fine-tuning and HaFT, respectively, by optimizing the objective of the group relative policy optimization algorithm \citep{GRPO} on a subset of the MATH training set. %Both HaFT and FFT start from the same pre-trained LLM. 
We evaluate the performance of full fine-tuning, HaFT, and the pre-trained LLM without post-training on the MATH-500 dataset \citep{lightman2023lets} in terms of the pass@$1$ score under the $2$-shot evaluation setting. For HaFT, we set $r=32$ and $k=2$ throughout the RL experiments.

As shown in Fig.~\ref{fig:haft_results}b, HaFT outperforms full fine-tuning on five out of the six LLMs. The average score across LLMs is $25.80\%$ for HaFT and $20.77\%$ for full fine-tuning, which shows the effectiveness of the HaFT method. The largest gains of HaFT over full fine-tuning occur on Qwen3-14B-Base (i.e., $59.0\%$ versus $49.4\%$) and Qwen3-8B-Base (i.e., $55.0\%$ versus $46.4\%$), corresponding to relative improvements of %\revdel{$9.6$ and $8.6$} 
19.43\% and 18.53\%. 
% HaFT also exceeds full fine-tuning by $5.6\%$ on Mistral-7B-v0.3, $4.8\%$ on Llama-3.1-8B, and $1.8\%$ on Llama-3.2-3B.
HaFT also exceeds full fine-tuning with %\revdel{$5.6\%$, $4.8\%$, and $1.8\%$} 
relative improvements as 116.67\%, 38.71\%, and 26.47\% on Mistral-7B-v0.3, Llama-3.1-8B, and Llama-3.2-3B, respectively. %\footnote{A bit verbose, revised.}

Comparisons with the pre-trained LLMs distinguish full fine-tuning and HaFT in terms of their performance. %improvements in mathematical reasoning from differences between adaptation methods. 
Specifically, HaFT matches the performance of pre-trained Mistral-7B-v0.3 and obtains performance improvement on the other five LLMs. For example, HaFT  improves the performance from $4.4\%$ to $17.2\%$ on Llama-3.1-8B, while  improving from $56.6\%$ to $59.0\%$ on Qwen3-14B-Base. Differently, under the same training settings, the performance of full fine-tuning falls below four pre-trained LLMs except Llama-3.1-8B and Llama-2-13B. %, whereas HaFT preserves or improves the score on all six. 
On Llama-2-13B,  HaFT performs comparably to full fine-tuning (i.e., $4.6\%$ vs. $4.8\%$) and both methods improve over pre-trained Llama-2-13B.

%These results extend the empirical evaluation of HaFT from supervised instruction tuning to reinforcement learning for mathematical reasoning. The parameterisation in Eq.~\eqref{HaFT_formulation_2} supports effective adaptation in this setting while keeping the pre-trained parameters frozen. %The observed gains support the applicability of HaFT under the reported training and evaluation conditions. %Their robustness across random seeds and alternative RL configurations remains to be assessed.

% \begin{table}[t]
% \centering
% \begin{tabular*}{\linewidth}{@{\extracolsep{\fill}}lrrrr@{}}
% \toprule
% Model & Base & FFT & HaFT & $\Delta$ vs.\ FFT \\
% \midrule
% Mistral-7B-v0.3 & \textbf{10.4} & 4.8 & \textbf{10.4} & $+5.6$ \\
% Llama-3.2-3B & 7.8 & 6.8 & \textbf{8.6} & $+1.8$ \\
% Llama-3.1-8B & 4.4 & 12.4 & \textbf{17.2} & $+4.8$ \\
% Qwen3-8B-Base & 51.2 & 46.4 & \textbf{55.0} & $+8.6$ \\
% Qwen3-14B-Base & 56.6 & 49.4 & \textbf{59.0} & $+9.6$ \\
% Llama-2-13B & 1.8 & \textbf{4.8} & 4.6 & $-0.2$ \\
% \midrule
% Mean & 22.03 & 20.77 & \textbf{25.80} & $+5.03$ \\
% \bottomrule
% \end{tabular*}
% \caption{Mathematical reasoning performance on MATH-500 under the $2$-shot setting. Base, FFT, and HaFT columns report pass@$1$ (\%). Base denotes the unadapted pre-trained model; FFT and HaFT start from the same pre-trained LLM. For HaFT, $r=32$ and $k=2$. The last column reports HaFT minus FFT in percentage points. The mean is unweighted across the six models, and bold marks the highest score among Base, FFT, and HaFT within each row, including ties.}
% \label{tab:math500_rlvr_base}
% \end{table}

\subsection*{HaFT for Downstream Tasks}

We fine-tune the same six pre-trained LLMs on the commonsense reasoning corpus provided by LLM-Adapters~\citep{llm-adapt}. We evaluate HaFT and full fine-tuning on eight commonsense reasoning benchmarks using the provided evaluation protocol. This experiment assesses HaFT on task-specific reasoning beyond instruction-following evaluation.

As shown in Fig.~\ref{fig:haft_results}c, HaFT achieves higher average accuracies than full fine-tuning on all six LLMs, with relative improvements ranging from %\revdel{0.48\% to 5.80\%}
0.59\% to 7.76\%. 
Across the eight benchmarks and six LLMs, HaFT performs better than full fine-tuning in 43 out of 48 cases. Llama-3.2-3B shows the largest improvement in terms of the average accuracy, rising from 74.77\% with full fine-tuning to 80.57\% with HaFT. According to the average performance across the six LLMs, the largest relative accuracy gains over full fine-tuning are 6.91\% on BoolQ, 6.67\% on WinoGrande, and 6.42\% on SIQA. These results show that HaFT can adapt pre-trained LLMs to the commonsense reasoning task by training only a small fraction of parameters. %\footnote{***this paragraph could be improved. Revised, we combined these isolated paragraphs into one paragraph.}

\subsection*{Sensitivity Analysis}

To study the effect of hyperparameters in HaFT, including the power $k$ and the rank $r$ of $A$ or $B$, on the performance, we perform sensitivity analysis across eight commonsense reasoning benchmarks in terms of the average accuracy. 

\begin{figure}[!htpb]
%\vskip -0.9in
    \centering
    \includegraphics[width=\linewidth]{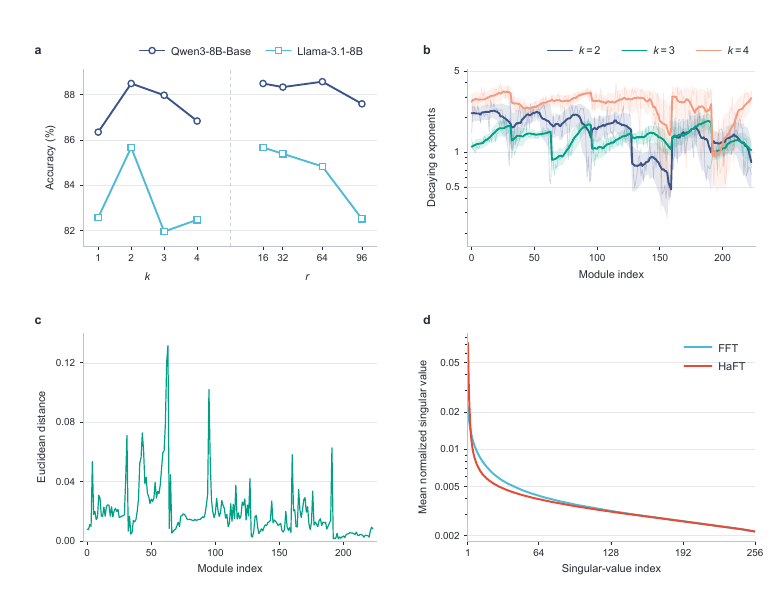}
\caption{\textbf{Sensitivity analysis and spectral analysis of HaFT.}
    \textbf{a,} Sensitivity analysis with respect to $k$ and $r$ is measured by the average accuracy across eight commonsense reasoning benchmarks on Qwen3-8B-Base and Llama-3.1-8B.
    \textbf{b,} We report estimated decaying exponents of $AB^T$ learned by HaFT for modules on Llama-3.1-8B by varying $k$. %Solid lines show centred rolling means with a window of $15$, and shaded bands indicate $\pm1$ rolling standard deviation, computed separately for each module type.
    \textbf{c,} The Euclidean distance between the spectra of the parameter updates of full fine-tuning and HaFT is reported.
    \textbf{d,} We compare mean normalized spectra of parameter updates of full fine-tuning and HaFT. For each module, the top $256$ singular values of the parameter update are divided by their sum, and the resulting spectrum is averaged across modules.
    %The vertical axes in \textbf{b} and \textbf{d} are logarithmic.
    }
    % \caption{Sensitivity of HaFT to the order of power $k$ and rank $r$.}
    \label{fig:analysis}
\end{figure}

Fig.~\ref{fig:analysis}a reports the performance of HaFT on Llama-3.1-8B and Qwen3-8B-Base by varying $k$ (with $r$ fixed at $16$) and $r$ (with $k$ fixed at $2$), respectively. When fixing $r$ to be 16, the HaFT method reaches near-peak performance on two LLMs at $k=2$. Compared with $k=1$, HaFT with $k=2$ brings nonlinearity in terms of $W_{\text{pre}}$ as shown in Eq.~(\ref{HaFT_formulation_2}) and increases the model capacity. Compared with $k=3$ or 4, HaFT with $k=2$ could be more numerically stable, making HaFT with $k=2$ perform better. Hence, HaFT with $k=2$ is preferred, making it the default setting for $k$.

When fixing $k$ to 2, HaFT shows comparable average performance on Qwen3-8B-Base when $r$ equals 16, 32, or 64, while the average performance on Llama-3.1-8B achieves the best at $r=16$. These observations mirror the phenomenon in Fig.~\ref{fig:rank_alpha_analysis} and Fig.~\ref{fig:rank_analysis} that the numerical ranks of Hadamard divisions are usually below 100. Hence, 16 and 32 could be two default settings for $r$ in HaFT, and they could also bring the computational efficiency as $r$ affects the computational complexity of the HaFT method. %  The two ablations confirm that the hyperparameters of HaFT are determined by the empirical structure of $\Delta W$ rather than by tuning.%\footnote{***To Chen Yang: complete this part.}

 % We examine the sensitivity of HaFT to the Hadamard power \(k\) and update rank \(r\) on Qwen3-8B-Base and Llama-3.1-8B, using the average accuracy across eight commonsense reasoning benchmarks (Fig. 3). With \(r=16\), both models perform best at \(k=2\): Qwen3-8B-Base achieves 88.50% accuracy, compared with 86.35–87.98% for the other powers, whereas Llama-3.1-8B achieves 85.67%, compared with 81.95–82.57%. Performance is less sensitive to moderate changes in rank. With \(k=2\), Qwen3-8B-Base remains within 0.24 percentage points across \(r=16\)–64 (88.34–88.58%), whereas the accuracy of Llama-3.1-8B decreases gradually from 85.67% at \(r=16\) to 84.83% at \(r=64\). Increasing the rank to 96 reduces accuracy for both models, to 87.60% and 82.51%, respectively. These results consistently favour \(k=2\) and show that increasing the rank does not necessarily improve downstream performance. We therefore fix \(k=2\) and select a moderate rank for each model, balancing downstream accuracy against parameter efficiency.

\subsection*{Spectral Analysis}

%to see whether the spectrum of the HADA method is similar to that of FFT and to see whether the singular values of HADA exhibit a power-law distribution.%\footnote{***To Chen Yang: complete this part.}

% Sections~\ref{sec2} and \ref{sec3} characterised the spectrum of post-training updates obtained by full fine-tuning. We now ask whether HaFT, which is constrained to the multiplicative low-rank parameterisation, reproduces the same spectral structure. Fig.~\ref{fig:alpha_diff_S} compares the singular spectrum of $M_k$ measured on FFT-trained models with that of the corresponding HaFT-trained models on the same task and base model. The two spectra agree throughout their dominant range, including the power-law decay exponent (FFT: $\alpha \approx XXX$; HaFT: $\alpha \approx XXX$), confirming that HaFT is not a heuristic approximation but recovers the same low-dimensional structure that emerges from full fine-tuning. 
% Fig.~\ref{fig:xxx} extends this comparison across XXX further base models with consistent results.

%Sections~\ref{sec2} and \ref{sec3} characterized the spectral structure of the parameter updates induced by FFT. We next investigated whether HaFT, which is constrained to the multiplicative low-rank parameterisation, produces updates with a similar spectral organization. 

In the formulation of the parameter update in the HaFT method (i.e., Eq.~(\ref{HaFT_formulation_2})), we do not explicitly require the spectrum of the learned part (i.e., $AB^T$) of the parameter update to be power-law decaying as Eq.~(\ref{HaFT_formulation}) did. Here we examine whether the spectrum of the learned $AB^T$ could follow power-law decaying. In Figs.~\ref{fig:appendixb_2}-\ref{fig:appendixb_4} that record the singular values of the learned $AB^T$ in HaFT with $k\in [2,4]$ for modules of Llama-3.1-8B when post-trained on the downstream commonsense reasoning task, we can see that the logarithm of singular values is approximately a linear function of the logarithm of the corresponding indices in the spectrum, which implies that the singular values of the learned $AB^T$ in HaFT follow power-law decaying.   
%To examine how the spectral profile of the effective HaFT update varies with the Hadamard power, we estimated the singular-value decay exponent \(\alpha\) across the adapted modules of . 
According to Fig.~\ref{fig:analysis}b that records the estimated decaying exponents, we can see that the estimated decaying exponents are positive, verifying power-law decayed spectrum in different modules. 
Moreover, for each module, the estimated decaying exponents corresponding to $k=4$ are usually the largest, while those of $k=2$ and $3$ are mixed. %ordered by the Hadamard power $k$, where $k=4$ generally produces the largest decaying exponent, $k=2$ and $k=3$ yield middle values, and $k=1$ gives the smallest one. 
Because a larger decaying exponent corresponds to a faster decay in the spectrum, those results indicate that increasing the Hadamard power produces parameter update with faster decay in the spectrum. Compared with Fig. \ref{fig:alpha_analysis}, the estimated decaying exponents in Fig.~\ref{fig:analysis}b are a bit smaller. One possible reason is that the training data of the downstream commonsense reasoning task have a much smaller size than the training data that is used to post-train Llama-3.1-8B to obtain Llama-3.1-8B-Instruct. 
In summary, though HaFT does not enforce the singular values of $AB^T$ to follow power-law decaying, HaFT can actually learn spectral decaying structure, which verifies the rationality of Eq. (\ref{HaFT_formulation_2}) in HaFT to replace Eq.~(\ref{HaFT_formulation}).
%Together, the spectral agreement with full fine-tuning and the persistent power-law-compatible decay support the premise that HaFT captures the principal spectral organization of post-training updates using a parameter-efficient representation.

Fig.~\ref{fig:analysis}c and Fig.~\ref{fig:analysis}d study the spectra of the parameter updates in full fine-tuning and HaFT post-trained on the downstream commonsense reasoning task for Llama-3.1-8B. Specifically, as shown in Fig.~\ref{fig:analysis}c, the Euclidean distance between the vectors of singular values for the parameter update of the two methods across modules has a median value of 0.0148 and a mean value of 0.0195, indicating that the two methods have similar spectra across modules. Hence, the HaFT method could mimic the full fine-tuning from the perspective of the spectrum. % is concentrated in a limited subset of matrices rather than being uniformly distributed throughout the model. 
The mean normalized singular values shown in Fig.~\ref{fig:analysis}d provide another view. HaFT is slightly different from full fine-tuning in the leading singular values,  
%places more mass in the leading singular values,\footnote{***from the figure, it seems that the leading singular values of FFT are larger.} 
after which the singular values of the two methods approach each other rapidly and become nearly indistinguishable in the tail of the spectrum. Thus, HaFT exhibits a normalized spectrum similar to full fine-tuning.% broad spectral-decay profile of the updates learned by FFT. 

% \begin{figure}[!htpb]
% %\vskip -0.9in
%     \centering
%     \includegraphics[width=0.8\linewidth]{Figures/different_power_S/alpha different power.png}
%     \caption{}
%     \label{fig:alpha_diff_S}
% \end{figure}

% \begin{figure}[!htpb]
% %\vskip -0.9in
%     \centering
%     \includegraphics[width=0.8\linewidth]{Figures/different_power_S/llama_different_power.png}
%     \caption{Spectral decay of HaFT across Hadamard powers}
%     \label{fig:alpha_diff_S}
% \end{figure}

% \begin{figure}[!htpb]
% %\vskip -0.9in
%     \centering
%     \includegraphics[width=0.8\linewidth]{Figures/llama_haft_fft_spectrum_similarity_composite.png}
%     \caption{Spectral correspondence between HaFT and FFT updates in Llama-3.1-8B. (\textbf{Left}): module-wise spectral distance between the FFT update $\Delta W_{\mathrm{FFT}}$ and the HaFT update $\Delta W_{\mathrm{HaFT}}$.
% (\textbf{Right}): mean normalized singular-value spectra.
% For each weight matrix, its singular values were divided by their sum and then averaged across all the matrices; the vertical axis is logarithmic.}
%     \label{fig:spectrum_similarity}
% \end{figure}

\subsection*{Comparison on Training Speed and Memory Cost}

\begin{figure}[!thpb]
    \centering
    \includegraphics[width=\linewidth]{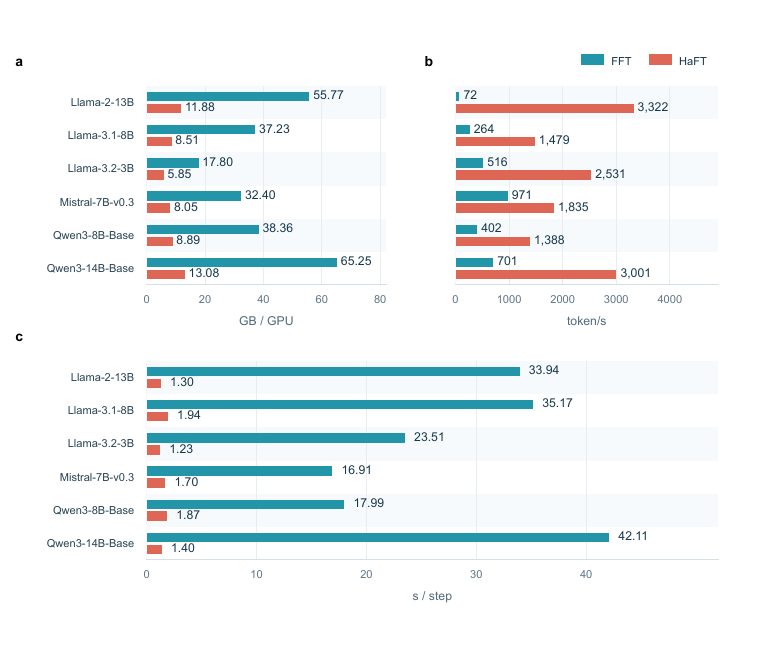}
    %\vskip -0.3in
\caption{\textbf{GPU memory usage and training efficiency of HaFT and full fine-tuning across six LLMs.}
    \textbf{a,} The mean of the peak GPU memory usage on four NVIDIA A100 80GB GPUs over three runs is reported by using the same training settings for both methods.
    \textbf{b,} We report the average training throughput over three independent runs under limited GPU memory with the largest feasible batch size for each method.
    \textbf{c,} We report the maximum of the mean of training step time at a batch size of $1$ per GPU over three runs.
    \textbf{b} and \textbf{c} use two A100 80GB GPUs for Llama-2-13B and Qwen3-14B-Base, two RTX 5000 16GB GPUs for Llama-3.2-3B, and two RTX 3090 24GB GPUs for Llama-3.1-8B, Mistral-7B-v0.3, and Qwen3-8B-Base. In this case, full fine-tuning stores optimizer states in the CPU memory to reduce the GPU memory usage, while HaFT can use the GPU memory only. In the legend, FFT denotes full fine-tuning.
    %\textbf{c} reports the maximum of the three run-level mean step times. 
    %Timing measurements exclude the first five warm-up steps.
    }    \label{fig:haft_training_efficiency}
\end{figure}

In Fig.~\ref{fig:haft_training_efficiency}a, we compare the peak GPU memory usage of HaFT and full fine-tuning across six LLMs using four NVIDIA A100 80GB GPUs on the commonsense reasoning task. HaFT reduces the peak GPU memory usage by $67.13\%$--$79.95\%$  relative to full fine-tuning across the six LLMs. For example, on Llama-2-13B and Qwen3-14B-Base, HaFT uses $11.88$ and $13.08$\,GB per GPU, respectively, while full fine-tuning uses $55.77$ and $65.25$\,GB.

We evaluate the training efficiency under limited GPU memory. Specifically, we use two A100 80GB GPUs for Llama-2-13B and Qwen3-14B-Base, two RTX 5000 16GB GPUs for Llama-3.2-3B, and two RTX 3090 24GB GPUs for Llama-3.1-8B, Mistral-7B-v0.3, and Qwen3-8B-Base. HaFT and full fine-tuning use the same hardware in each configuration. Under such settings, full fine-tuning without CPU optimizer offloading exceeds the available GPU memory and therefore with offloading, we store optimizer states in the CPU memory to obtain runnable full fine-tuning, while HaFT runs without offloading. Fig.~\ref{fig:haft_training_efficiency}b compares the average throughput at the largest feasible batch size for each method, where the throughput measures the number of training tokens processed per second. According to the results in Fig.~\ref{fig:haft_training_efficiency}b, HaFT achieves $1.89$--$46.14\times$ the throughput of full fine-tuning across the six LLMs.

Fig.~\ref{fig:haft_training_efficiency}c shows the time cost of each training step at a batch size of $1$ per GPU in the setting of limited GPU memory. For each configuration, we report the maximum of the mean step time from three independent runs after excluding warm-up steps. The maximum of the mean step time ranges from $1.23$ to $1.94$ seconds for HaFT and from $16.91$ to $42.11$ seconds for full fine-tuning, corresponding to $9.62$--$30.08\times$ speedup. These results show that HaFT substantially reduces GPU memory requirements and improves the training efficiency in the memory-constrained setting.

\section*{Discussion}

In this work, based on the analysis of parameters in 42 pairs of pre-trained and post-trained LLMs, we revealed that there is a nonlinear relationship between them, which could have some implications beyond parameter-efficient fine-tuning. First, pre-trained LLMs could contain useful knowledge, where parameters in pre-trained LLMs can be used to characterize those in post-trained LLMs. Second, post-trained LLMs could have a close relationship to pre-trained LLMs in terms of model parameters via Hadamard division. %Here we show that their relationship are connected via their parameters and power-law decayed spectrums under Hadamard division. 
Built on this finding, we introduced HaFT, a parameter-efficient fine-tuning framework that substantially improves adaptation efficiency over full fine-tuning while maintaining competitive or superior performance across supervised fine-tuning and reinforcement learning tasks. Unlike existing parameter-efficient approaches that primarily rely on some assumption such as the low-rank structure over parameter update, the proposed HaFT method addresses the challenge of representing high-rank parameter updates with a compact set of trainable parameters, enabling effective knowledge adaptation. %without modifying the model parameters of pre-trained LLMs.

%In this work, we introduced [METHOD], a parameter-efficient fine-tuning framework that substantially improves adaptation efficiency while maintaining competitive or superior downstream performance across diverse language understanding and generation tasks. Unlike existing parameter-efficient approaches that primarily optimize the trade-off between trainable parameters and predictive accuracy, our method explicitly addresses [key scientific challenge], enabling more effective knowledge adaptation without modifying the majority of model parameters.

% These findings have several broader implications. First, they suggest that effective adaptation of large language models does not necessarily require increasing the number of trainable parameters. Instead, our results indicate that carefully designing the parameterization and optimization pathway can yield comparable representational flexibility at substantially lower computational cost. This observation provides further evidence that the capacity required for downstream adaptation may be distributed differently from that required for large-scale pretraining.

% Second, the consistent improvements observed across multiple model families, scales, and evaluation settings suggest that the proposed mechanism captures a general property of efficient adaptation rather than exploiting characteristics of a particular architecture or benchmark. Such robustness may facilitate the deployment of increasingly capable language models under practical constraints including limited memory, computation, and communication bandwidth.

There are several limitations that motivate future work to realize the potential of HaFT. 
We hope to investigate the interaction between the proposed framework and emerging adaptation paradigms, including retrieval-augmented systems, test-time adaptation, and continual model personalization. It will also be valuable to understand whether similar principles to HaFT can improve the adaptation efficiency in multi-modal foundation models, such as vision-language models and multi-modal LLMs. Such studies could contribute to a broader understanding of parameter-efficient fine-tuning across modern artificial intelligence systems.

The computational demands associated with adapting LLMs raise important questions regarding the sustainability of the future development of artificial intelligence. Conventional full fine-tuning requires substantial memory capacity, optimization computation, and energy consumption, particularly when models are repeatedly adapted for different domains or users. By updating only a small number of parameters while preserving the majority of pre-trained LLMs, HaFT provides a more resource-efficient pathway for model specialization. Although the absolute environmental impact depends on many system-level factors, including hardware characteristics, electricity sources, and deployment patterns, reducing computational costs as HaFT did represents an important step toward improving the efficiency and sustainability of foundation model ecosystems.

\section*{Methods}

\subsection*{Definitions}

In this section, we introduce formal definitions for power-law decayed spectrum and numerical rank.
\begin{definition}[Power-Law Decayed Spectrum]
For a matrix $M\in\mathbb{R}^{d\times m}$, its spectrum consists of a vector of singular values $\bm{\sigma}=(\sigma_1,\ldots,\sigma_n)$, where $n$ equals $\min(d,m)$ and $\sigma_1\ge \sigma_2\ge \ldots\ge \sigma_n\ge 0$. It is said that $M$ has a power-law decayed spectrum if $\bm{\sigma}$ satisfies
\begin{equation}
\sigma_i\approx c\cdot i^{-\alpha},\label{eq_power_law}
\end{equation}
where $c$ is a constant to control the overall scale of the spectrum and $\alpha>0$ denotes the decaying exponent to control how quickly singular values decrease. \label{def_power_law_decaying_spectrum}
\end{definition}
\begin{definition}[Numerical Rank]
For a matrix $M\in\mathbb{R}^{d\times m}$, its spectrum consists of a vector of singular values $\bm{\sigma}=(\sigma_1,\ldots,\sigma_n)$, where $n$ equals $\min(d,m)$ and $\sigma_1\ge \sigma_2\ge \ldots\ge \sigma_n\ge 0$. Given a tolerance parameter \( \epsilon \), where $0< \epsilon<1$ is close to zero, the numerical rank of $M$ is defined as
\[
\operatorname{nrank}_\epsilon(M) = \max\{j|\sigma_j >\epsilon \cdot \sigma_1 \}.
\]\label{def_numerical_rank}
\end{definition}
According to this definition, the numerical rank equals the number of singular values larger than the positive threshold $\epsilon \cdot \sigma_1$. It is easy to see that for any matrix, its numerical rank is not greater than its rank, which equals the number of positive singular values. If not otherwise specified, the tolerance parameter $\epsilon$ is set to $10^{-3}$. % and can be omitted for notational simplicity.

% \begin{definition}[Effective Rank~\cite{erank}]
% For a matrix $M\in\mathbb{R}^{d\times m}$, its spectrum consists of a vector of singular values $\bm{\sigma}=(\sigma_1,\ldots,\sigma_n)$, where $n$ equals $\min(d,m)$ and $\sigma_1\ge \sigma_2\ge \ldots\ge \sigma_n\ge 0$. The effective rank of $M$ is formulated based on the Shannon entropy of normalized singular values as
% \begin{align}
% \operatorname{erank}(M) = \exp\left( -\sum_{i=1}^n p_i \ln p_i \right),\label{eq_def_erank}
% \end{align}
% where $p_i = \frac{\sigma_i}{\sum_{j=1}^n \sigma_j}$ for $i=1,\ldots,n$ denotes the $i$-th normalized singular value.\label{def_effective_rank}
% \end{definition}

\subsection*{Estimation for Power-Law Decayed Spectrum}

Suppose that a matrix $M\in\mathbb{R}^{d\times m}$ has a power-law decayed spectrum defined in Definition \ref{def_power_law_decaying_spectrum}.  
Eq.~(\ref{eq_power_law}) can be reformulated as
$\ln \sigma_i\approx \ln c-\alpha\ln i$, 
where $\ln$ denotes the natural logarithm function with base $e$. 
Hence, if $\ln \sigma_i$ is approximately a linear function of $\ln i$ for $i=1,\ldots,n$, the spectrum could be power-law decaying. %This can be verified by plotting in a figure. If so, we can estimate the two parameters $c$ and $\alpha$ as follows. 

To estimate $c$ and $\alpha$ for the spectrum of $M$, we use the $\ell_1$ loss to formulate the objective function as
\begin{equation}
\min_{c,\alpha} \sum_{i=1}^n |\ln \sigma_i-\ln c+\alpha \ln i|,\label{power_law_obj_L_1}
\end{equation}
where $n$ equals $\min(d,m)$ and $|\cdot|$ denotes the absolute value. In problem (\ref{power_law_obj_L_1}), the $\ell_1$ loss used is robust to the case that some singular values do not strictly follow the power-law decaying. To solve problem (\ref{power_law_obj_L_1}), we can use gradient descent methods. 

\subsection*{Relation between Decaying Exponent and Numerical Rank}

With the notations defined in the previous section, suppose we are given a matrix $M\in\mathbb{R}^{d\times m}$, whose spectrum satisfies 
\begin{equation}
\sigma_i= c\cdot i^{-\alpha},\label{eq_power_law_2}
\end{equation}
where for ease of analysis, Eq. (\ref{eq_power_law_2}) replaces approximate equality in Eq. (\ref{eq_power_law}) with exact equality. 

According to Eq. (\ref{eq_power_law_2}), we have \( \sigma_1 = c \). To obtain the numerical rank defined in Definition \ref{def_numerical_rank}, we have
\[
c\cdot j^{-\alpha} > \epsilon \cdot c \quad \Rightarrow \quad j^{-\alpha} > \epsilon \quad \Rightarrow \quad j < \epsilon^{-1/\alpha},
\]
which implies 
$\operatorname{nrank}_\epsilon \approx \epsilon^{-1/\alpha}$. 
When \( \alpha \) is large, corresponding to fast decay, \( \operatorname{nrank}_\epsilon \) could be small. For example, when \( \alpha\) equals 3 and \( \epsilon\) equals $10^{-3}$,  \( \operatorname{nrank}_\epsilon \approx (10^{-3})^{-1/3} = 10 \), which is low.

% If \( \alpha \) is **small** (slow decay), \( 1/\alpha \) is large.  
%   Example: \( \alpha = 0.1 \), \( \epsilon = 10^{-3} \),  
%   \( r_\epsilon \approx (10^{-3})^{-10} = 10^{30} \) — astronomically large (but bounded by matrix dimension in practice). But if \( n \) is, say, \( 10^4 \), then we quickly reach \( \min(m,n) \) anyway.

A low numerical rank means  \( \operatorname{nrank}_\epsilon \ll n \). Since \( \operatorname{nrank}_\epsilon \approx \epsilon^{-1/\alpha} \), we have
\[
\epsilon^{-1/\alpha} \ll n \quad \Rightarrow \quad -\frac{1}{\alpha}\ln \epsilon \ll \ln n \quad \Rightarrow \quad \alpha \gg \frac{\ln \frac{1}{\epsilon}}{\ln n}.
\]
Hence, whether the numerical rank is low depends strongly on \( \alpha \), \( \epsilon \), and \( n \).

The derivative of $\operatorname{nrank}_\epsilon$ with respect to $\alpha$ is $\frac{d \operatorname{nrank}_\epsilon}{d\alpha}\approx\frac{\ln\epsilon}{\alpha^2}\exp(-\ln\epsilon/\alpha)$. 
This derivative is negative since $\epsilon<1$ and $\ln \epsilon<0$. Hence, when $\alpha$ becomes larger, the numerical rank becomes smaller. This is because fewer leading singular values dominate the entire spectrum when $\alpha$ becomes larger.

\subsection*{Modeling in HaFT}

In the HaFT method, the objective function is originally formulated as
\begin{align}
\min_{U,V,\hat{c},\hat{\alpha}}&\  \mathcal{L}_{\text{post}}(W')\nonumber\\
\mathrm{s.t.}&\ W'=W_{\text{pre}}+ W_{\text{pre}}^{[k]}\odot (USV^T),\ S=\hat{c}\cdot \operatorname{diag}(1, 2^{-\hat{\alpha}},\ldots, r^{-\hat{\alpha}})\nonumber\\
&\ U^TU=I_r,\ V^TV=I_r,\ \hat{c}>0,\ \hat{\alpha}>0,\label{HaFT_orig_obj}
\end{align}
where $\mathcal{L}_{\text{post}}(\cdot)$ denotes the loss function of the post-training technique used. 
Problem \eqref{HaFT_orig_obj} is a constrained optimization problem, which makes gradient descent methods not directly applicable. To resolve this issue, we can relax the orthogonal constraints on $U$ and $V$ to be regularizers and the modified objective function is formulated as 
\begin{align}
\min_{U,V,\tilde{c},\tilde{\alpha}} &\ \mathcal{L}_{\text{post}}(W')+\gamma(\|U^TU-I_r\|_F^2+\|V^TV-I_r\|_F^2)\label{HaFT_relaxed_obj}\\
\mathrm{s.t.}&\ W'=W_{\text{pre}}+ W_{\text{pre}}^{[k]}\odot (USV^T),\ S=\exp\{\tilde{c}\}\cdot \operatorname{diag}(1, 2^{-\exp\{\tilde{\alpha}\}},\ldots, r^{-\exp\{\tilde{\alpha}\}}),\nonumber
\end{align}
where $\hat{c}$ and $\hat{\alpha}$ are reparameterized as $\hat{c}=\exp\{\tilde{c}\}$ and $\hat{\alpha}=\exp\{\tilde{\alpha}\}$ to guarantee their positivity,  $\|\cdot\|_F$ denotes the Frobenius norm of a matrix, and $\gamma$ is a positive hyperparameter. 
The penalty term in problem (\ref{HaFT_relaxed_obj}) encourages $U$ and $V$ to satisfy the orthogonality constraints. As $\gamma$ increases, violations of these orthogonality constraints are increasingly penalized. Thus, problem (\ref{HaFT_relaxed_obj}) provides a penalized relaxation of problem (\ref{HaFT_orig_obj}). 
%It is easy to see that when $\gamma$ is large enough, problem \eqref{HaFT_relaxed_obj} is equivalent to problem \eqref{HaFT_orig_obj}. %However, problem \eqref{HaFT_relaxed_obj} is still a constrained optimization problem due to the constraints on $\hat{c}$ and $\hat{\alpha}$. Then we reparameterize $\hat{c}$ and $\hat{\alpha}$ as $\hat{c}=\exp\{\tilde{c}\}$ and $\hat{\alpha}=\exp\{\tilde{\alpha}\}$ to guaranty their positiveness. Then problem \eqref{HaFT_relaxed_obj} can be simplified as
% \begin{align}
% \min_{U,V,\tilde{c},\tilde{\alpha}} &\ \mathcal{L}_{\text{post}}(W')+\gamma(\|U^TU-I_r\|_F^2+\|V^TV-I_r\|_F^2)\label{HaFT_relaxed_obj_2}\\
% \mathrm{s.t.}&\ W'=W_{\text{pre}}+ W_{\text{pre}}^{[k]}\odot (USV^T),\ S=\exp\{\tilde{c}\}\cdot \operatorname{diag}(1, 2^{-\exp\{\tilde{\alpha}\}},\ldots, r^{-\exp\{\tilde{\alpha}\}}).\nonumber
% \end{align}
Problem \eqref{HaFT_relaxed_obj} is an unconstrained optimization problem with respect to $U$, $V$, $\tilde{c}$, and $\tilde{\alpha}$. Therefore, gradient descent methods could solve it.

\subsubsection*{Relaxed Formulation}

Although problem \eqref{HaFT_relaxed_obj} can be solved by gradient descent methods, it is not easy to set $\gamma$ appropriately. If we set a large value to $\gamma$, $U$ and $V$ could be orthogonal, but the loss $\mathcal{L}_{\text{post}}(W')$ may not be optimized sufficiently, leading to suboptimal performance. If $\gamma$ is set to be a small value, then $U$ and $V$ could be significantly different from  orthogonal matrices, making them not suitable for singular value decomposition.

To alleviate this issue, we propose a relaxed formulation by introducing two new variables $A\in\mathbb{R}^{d\times r}$ and $B\in\mathbb{R}^{m\times r}$ as $A=US^{\frac{1}{2}}$ and $B=VS^{\frac{1}{2}}$. It is easy to see that $A$ and $B$ could be non-orthogonal. Moreover, after absorbing $S$ into $A$ and $B$, we do not need to model $S$ directly. Therefore, $A$ and $B$ have no constraints. By plugging $A$ and $B$ into Eq.~\eqref{HaFT_formulation}, $W'$ can be reformulated as
$W'=W_{\text{pre}}+W_{\text{pre}}^{[k]}\odot (AB^T)$. 
% W'=W_{\text{pre}}+\frac{\sqrt{md}}{\|W_{\text{pre}}^{[k]}\|_F}W_{\text{pre}}^{[k]}\odot (AB).
% \end{align}
Then the objective function can be reformulated as
\begin{align}
\min_{A,B} \ \mathcal{L}_{\text{post}}(W')\ \ \mathrm{s.t.}\ W'=W_{\text{pre}}+ W_{\text{pre}}^{[k]}\odot (AB^T).\label{HaFT_reformualted_obj}
\end{align}
Problem \eqref{HaFT_reformualted_obj} is an unconstrained optimization problem with respect to $A$ and $B$, and we can use gradient descent methods to solve it to obtain a solution denoted by $A^*$ and $B^*$. 
Problem (\ref{HaFT_reformualted_obj}) relaxes the prescribed power-law structure of the singular values in problem (\ref{HaFT_orig_obj}) by using a rank-at-most-$r$ matrix $AB^T$. After optimization, we perform singular value decomposition on $A^*(B^*)^T$ to examine whether its singular values approximately follow a power-law decaying. 
%Then we can perform the singular value decomposition on $A^*(B^*)^T$ as $A^*(B^*)^T=U^*S^*(V^*)^T$ and empirically verify whether the diagonal entries of $S^*$ approximately follow power-law decay. 
An additional advantage of problem (\ref{HaFT_reformualted_obj}) over problem (\ref{HaFT_orig_obj}) is that $AB^T$ does not require its spectrum to strictly follow the power-law decaying as problem \eqref{HaFT_orig_obj} did, which could increase the flexibility of HaFT. Therefore, we adopt this relaxed formulation in HaFT.

%This adaptation composition implies that $\Delta W$ can be approximated as a structured perturbation of $W_{\text{pre}}$, with $AB$ capturing global patterns while $W_{\text{pre}}^{[k]}$ introduces local scaling. This approach reduces the number of trainable parameters during post-training from $d \cdot m$ (full fine-tuning) to $r \cdot (d + m)$, achieving significant computational and storage savings. The decomposition into $A$ and $B$ allows for more flexible optimization, as the low-rank structure is explicitly parameterized through the product $AB$ rather than a single matrix $\Delta W$.

\subsubsection*{Initialization}

%For a linear layer $h = W_0 x$, HiRA modifies the forward pass of this layer as
% \begin{align*}
%     h &= W'x=W_0 x + (W_0 \odot (AB)) x.
% \end{align*}

To ensure that the initial value of parameter update does not modify the original LLMs, we require the initial value of parameter update to be zero matrices. %To achieve this, the initial values for $\Delta W$ could be zero matrix. 
Under this requirement, $A$ is initialized to be a zero matrix, while $B$ is initialized by the kaiming initialization~\cite{kaiming_init}, where we assume that the parameter $W'$ is right multiplied by the input (i.e., $W'x$).  

\subsection*{Training details}

For supervised fine-tuning, we train the HaFT method on six pre-trained LLMs, including  Llama-2-13B,  Llama-3.1-8B, Llama-3.2-3B, Mistral-7B-v0.3,
Qwen3-8B-Base, and Qwen3-14B-Base, using an instruction-following corpus. The HaFT method sets $r$ and $k$ to be 32 and 2, respectively, and it is % rank $r\!=\!32$ and Hadamard power $k\!=\!2$, 
applied to the query, key, value, output, up, gate, and down projection module within each Transformer layer. 
The number of the learnable parameters in HaFT amounts to roughly $1\%$ of that of the pre-trained LLM, e.g., $83.9$M vs. $8.03$B for Llama-3.1-8B.
% Trainable-parameter counts from training logs / architecture:
%   Llama-3.2-3B: 48.6M / 3.26B = 1.49%;  Llama-3.1-8B: 83.9M / 8.11B = 1.03%;
%   Llama-2-13B: 125.2  M / 13.0B = 0.96%;  Mistral-7B-v0.3: 83.9M / 7.33B = 1.14%;
%   Mistral-Small-24B: 184.8M / 23.6B = 0.78%;  Qwen3-8B-Base: 87.3M / 8.28B = 1.05%;
%   Qwen3-14B-Base: 128.5M / 14.8B = 0.87%.
Each sample is rendered with the chat template of the corresponding pre-trained LLM and cast into a prompt-completion pair. The training loss is computed on response tokens only, with the prompt tokens masked. The training process is conducted for $3$ epochs for all the LLMs with the AdamW optimizer~\cite{adamw} at a maximum learning rate of $10^{-3}$, using a cosine learning rate schedule with $10\%$ warm-up, weight decay $0.01$, per-device batch size $4$, gradient accumulation $1$, and the maximum sequence length $2048$. All experiments are run on $4$ A100 GPUs. The full fine-tuning is trained on the same data with the same schedule at a maximum learning rate of $10^{-5}$. For both HaFT and full fine-tuning, each configuration is trained in three independent runs using random seeds $36$, $3407$, and $12345$. %\footnote{***only use one seed? // Revised} %, with larger models\footnote{***how large?} sharded\footnote{***what does this mean?} via DeepSpeed ZeRO-3~\cite{zero}.
%\footnote{Maybe there is no need to explain ZeRO-3 and Sharding. I commented it out.}

For reinforcement learning, HaFT and full fine-tuning are initialized from the same six pre-trained LLMs as the supervised fine-tuning case.  %Llama-2-13B, Llama-3.1-8B, Llama-3.2-3B, Mistral-7B-v0.3, Qwen3-8B-Base, and Qwen3-14B-Base. 
We use the group relative policy optimization method~\citep{GRPO} on the fixed subset of the MATH training set. This subset contains $1{,}736$ problems in difficulty levels 1 to 3.
For HaFT, we set $r=32$ and $k=2$. HaFT is applied to the query, key, value, and output projections in the attention module and the up, gate, and down projections in the feedforward blocks. %The pre-trained weights remain frozen while the low-rank factors are optimized.
HaFT is trained for one epoch with a maximum learning rate of $10^{-4}$, a cosine schedule with $10\%$ warm-up, weight decay as $0$, KL coefficient as $0.1$, per-device batch size as $1$, and gradient accumulation as $1$. We generate $8$ rollouts per prompt at a sampling temperature of $1.1$ and a nucleus-sampling probability threshold of $0.95$. The gradient-clipping threshold is set to $0.3$, the maximum prompt length is $768$, and the maximum completion length is $384$. Experiments are conducted on $4$ to $32$ V100 GPUs, depending on the size of LLMs, with the bf16 precision. %\footnote{***what is the meaning of this sentence? //Revised}.
For both HaFT and full fine-tuning, each configuration is trained once, with the training seed specified as $36$.
%Optimizer, tokenizer random seeds, and dataset shuffle are fixed at $36$ for reproducibility.%\footnote{***To Qiushi: complete this part.}

For downstream commonsense reasoning, the HaFT method with $k$ equal to 2 %\footnote{***what is $s$? $k$?} 
is applied to the seven linear projection modules as before within pre-trained LLMs, and it is trained via supervised fine-tuning on the combined commonsense reasoning corpus~\citep{llm-adapt} for $3$ epochs with the batch size as $32$ and the maximum sequence length as $1024$. The rank $r$ and the maximum learning rate $l_r$ are tuned per model as $(r,l_r)=(32,2{\times}10^{-3})$ for Llama-2-13B, $(32,5{\times}10^{-3})$ for Llama-3.1-8B, $(32,2{\times}10^{-3})$ for Llama-3.2-3B,  $(16,8{\times}10^{-3})$ for Mistral-7B-v0.3, $(16,5{\times}10^{-3})$ for Qwen3-8B-Base, and $(16,5{\times}10^{-3})$ for Qwen3-14B-Base. The training process uses the AdamW optimizer with the cosine schedule, $10\%$ warm-up, weight decay $0$, and bf16 mixed precision. %\footnote{remove zero-3 here.}
% under DeepSpeed ZeRO-3. 
Following the LLM-Adapters protocol~\citep{llm-adapt}, we fine-tune each model on the combined training data from all eight commonsense reasoning benchmarks. The resulting model is then evaluated separately on each benchmark. %\footnote{***this sentence is incomplete.}\footnote{***To Qiushi: complete this part. // Added}
We repeat each experiment three times by using random seeds $36$, $3407$, and $12345$.%\footnote{***introduce seed \color{blue}{*** done.}}%\footnote{***To Qiushi: complete this part.}
% We repeat each experiment using random seeds $36$, $3407$, and $12345$.
%\footnote{repeated seed description, removed.}

\subsection*{Inference details}

For supervised fine-tuning, all methods are evaluated in a zero-shot setting on the IFEval benchmark~\citep{ifeval} using lm-evaluation-harness at \url{https://github.com/EleutherAI/lm-evaluation-harness}. This open-source framework provides a common interface for generating model responses and computing benchmark scores. For IFEval, it applies automatic checks to determine whether each response follows the requested instructions. We apply the chat template of each LLM to its prompts. For Llama-2-13B, we make a minimal template adjustment to support system messages while preserving the token layout. Responses are sampled with a maximum of $512$ new tokens, a temperature of $1.0$, and a nucleus-sampling threshold of $p=1.0$, where $p=1.0$ retains the full token distribution. %\footnote{***what is $p$? \\changed to nucleus sampling}.
At each generation step, the nucleus sampling retains the smallest set of most probable tokens whose cumulative probability reaches $p$.  %\footnote{Description for top-p sampling.}
% Following \cite{ifeval}, we report the instruction-level and prompt-level accuracies under both the strict and loose criteria, where the former is the fraction of individual instructions satisfied by the responses and the latter is the fraction of prompts whose instructions are all satisfied, and follow \cite{internlm2} to report the unweighted mean of these four accuracies as the IFEval average.
Following IFEval\cite{ifeval}, we report four accuracies, including the strict instruction-level accuracy, loose instruction-level accuracy, strict prompt-level accuracy, and loose prompt-level accuracy. An instruction-level accuracy denotes the percentage of individual instructions satisfied, while a prompt-level accuracy measures the percentage of prompts for which all instructions are satisfied. The strict evaluation checks the original response and the loose evaluation also checks variants obtained by removing asterisks, the first line, the last line, or combinations of those edits. An instruction is considered satisfied if the original response or any variant passes the check. Following InternLM2 \cite{internlm2}, we report the average of those four accuracies as the IFEval average.
%\footnote{***introduce the performance metrics// added and revised}

% For reinforcement learning, all the methods are evaluated on MATH-500~\citep{lightman2023lets} under a $2$-shot setting with the same prompt template as base LLMs used during training. We generate $2$ samples per problem at temperature $0.6$ and top-$p\!=\!0.95$\footnote{***what is $p$?}, and report pass@$1$ as the primary metric. The scores of base LLMs are obtained under the identical prompt template and decoding configuration. Answers\footnote{***what is the difference between `answer' and `response' used before?} are extracted from the boxed span and compared to gold via symbolic equivalence, and hence no verifier or reward model is used during the inference process. %\footnote{***To Qiushi: complete this part.}
For reinforcement learning, we evaluate the pre-trained LLMs without post-training and the LLMs post-trained by full fine-tuning and HaFT on MATH-500~\citep{lightman2023lets}. By following JointThinking~\citep{wu2025thinking}, all methods use the same $2$-shot prompt containing two working examples, with identical decoding settings. %Such two-shot prompting setting has also been examined on MATH-500, %.\footnote{***is there any work using the same setting? if yes, cite it. //Added}, 
%using the same prompt template and decoding configuration~\citep{wu2025thinking}.
We generate $1$ response per problem at a temperature of $0.6$ and a nucleus-sampling probability threshold of $0.95$, and report the performance in terms of pass@$1$, which is the percentage of problems for which the first generated response gives the correct answer. %; the second response does not affect the score. %\footnote{Added explanation of pass@1} 
The final mathematical answer is extracted from the boxed span of each generated response and checked for symbolic equivalence to the true answer. This check is applied after the generation, and no reward model is used to guide the generation or to re-rank the responses.%\footnote{***introduce the performance metrics}

For downstream commonsense reasoning, we evaluate on eight benchmarks~\cite{llm-adapt}, including BoolQ~\cite{boolq}, PIQA~\cite{piqa}, SIQA~\citep{siqa}, HellaSwag~\citep{hella}, WinoGrande~\citep{winoGrande}, ARC-e~\citep{arc-ce}, ARC-c~\citep{arc-ce}, and OpenBookQA~\citep{obqa}. %\footnote{***introduce each dataset in more details}
Following the original protocol \citep{llm-adapt}, each benchmark is evaluated in a zero-shot, greedy-decoding manner with benchmark-specific templates for answer prompts. %\footnote{***introduce the performance metrics //added}
We report the accuracy for each dataset, defined as the proportion of examples for which the generated answer matches the true answer. The overall average is defined as the mean of the accuracies on the eight datasets.

%\subsection*{Evaluations}

% Another alternative formulation is 
% \begin{align}
% W'=W_{pre}+W_{pre}^k\odot (U\mathrm{diag}(ck^{-\alpha}|k=1,\ldots,r)V^T),
% \end{align}
% where $U\in\mathbb{R}^{d\times r}$ and $V\in\mathbb{R}^{m\times r}$ are supposed to be orthogonal. The objective function is formulated as
% \begin{equation}
% L+\lambda(\|U^TU-I\|_F^2+\|V^TV-I\|_F^2)
% \end{equation}

% Moreover, we can assume that there exists an index $i_{max}$ such that for $i\le i_{max}$, $s_i$ follows the power-law decay. Here we need to determine $i_{max}$.
% \begin{equation}
% i_{max}=\min_i\left[\max_{j\le i}\frac{1}{j}\sum_{k=1}^j \left|\ln s_k-(\ln c^{(i)}-\alpha^{(i)}\ln k)\right|\right],
% \end{equation}
% where $c^{(i)}$ and $\alpha^{(i)}$ denote the estimation of $c$ and $\alpha$ in problem (\ref{power_law_obj}) based on the first $i$ elements in $s$, respectively.

\subsection*{Datasets}

\subsubsection*{Supervised fine-tuning}

The supervised fine-tuning corpus is constructed from five open-source instruction-following datasets, including Alpaca~\cite{alpaca}, GPTeacher~\cite{gpteacher}, OpenOrca~\cite{OpenOrca}, Dolly~\cite{dolly}, and Open-Platypus~\cite{open-platypus}, sampled at proportions 25\%, 20\%, 30\%, 10\%, and 15\% to balance instruction-response styles. The combined raw dataset contains 98,560 samples. After removing examples with empty prompts or responses, responses outside the range of $8$ to $1024$ tokens, and duplicate prompt--response pairs, the size of the dataset is reduced to 81,941, of which 81,121 samples are used for training and 820 samples for validation based on the stratified sampling. In this setting, the evaluation dataset is the IFEval benchmark~\citep{ifeval}, which includes 541 samples.%\footnote{***complete it //revised}

% Each sample is rendered with a fixed template as
% \begin{quote}
% \texttt{System: \{system\_prompt\}}\\
% \texttt{User: \{instruction\}\{input\}}\\
% \texttt{Assistant: \{response\}}
% \end{quote}
% with the default system prompt ``You are a helpful assistant''. We deliberately avoid to use model-specific special tokens so that the same data can be used across all LLMs. Chain-of-thought traces are stripped from responses to keep targets concise. Specifically, we remove response lines that begin with predefined reasoning markers, such as ``Explanation'' or ``Let's think step by step''. 
%The sequence length is capped at 1024 tokens with prompts left-truncated and responses kept intact, and samples with responses shorter than 8 tokens are dropped. Such filtering removes 9{,}440 samples with short responses, 135 samples exceeding the length cap, and 7{,}044 duplicated prompt-response pairs.

\subsubsection*{Reinforcement learning}

The training corpus is constructed from the training split of the MATH benchmark. MATH assigns problems to five difficulty levels within each subject, from level $1$ (easiest) to level $5$ (hardest). Using these original labels, we retain only problems at levels $1$, $2$, and $3$ with an extractable reference answer, yielding $3{,}472$ problems. We then randomly select $50\%$ of those problems with seed $36$, resulting in a fixed training subset of $1{,}736$ problem--answer pairs.

We evaluate on the MATH-500 benchmark~\citep{lightman2023lets}, which contains $500$ problems from the MATH test set. The benchmark covers seven subjects: prealgebra, algebra, intermediate algebra, counting and probability, precalculus, geometry, and number theory. The evaluation set covers the full difficulty range, from level $1$ to level $5$. Each problem includes a reference solution and a final answer. %All models are evaluated under the same $2$-shot setting, and we use the pass@$1$ as the performance metric.%\footnote{***This paragraph is a bit short. It is better to add more content about datasets. //Extended}% using the $2$-shot protocol described in Inference details. These experiments use the six pre-trained base models listed in Table~\ref{tab:math500_rlvr_base}.

% For RLVR experiments we use the RLVR-IFeval split released with Tulu 3 \cite{tulu3}\footnote{\url{https://huggingface.co/datasets/allenai/RLVR-IFeval}}. Each prompt is drawn from the Tulu 2 SFT mixture \cite{tulu2} and is paired with one or more verifiable instruction-following constraints in the style of IFEval \cite{ifeval} (for example, ``answer in fewer than 100 words'' or ``include the word `because' in your response''). Constraint satisfaction is checked by rule-based verifiers from the IFEval codebase, yielding a binary, deterministic per-sample reward
% \[
% r(y \mid x) = \begin{cases}
% 1 & \text{if } y \text{ satisfies every constraint specified in } x,\\
% 0 & \text{otherwise.}
% \end{cases}
% \]
%Policy optimisation uses GRPO \cite{GRPO}; algorithm-specific hyperparameters are reported in the Training details subsection.

\subsubsection*{Downstream commonsense reasoning}

For commonsense reasoning, we follow the data splits provided by LLM-Adapters~\cite{llm-adapt}, and the combined corpus comprises $170,420$ query-answer pairs across eight benchmarks, including BoolQ~\cite{boolq}, PIQA~\cite{piqa}, SIQA~\citep{siqa}, HellaSwag~\citep{hella}, WinoGrande~\citep{winoGrande}, ARC-e~\citep{arc-ce}, ARC-c~\citep{arc-ce}, and OpenBookQA~\citep{obqa}. %including BoolQ \cite{boolq} for yes/no question answering, PIQA \cite{piqa} for physical commonsense reasoning, SIQA \cite{siqa} for social reasoning, HellaSwag \cite{hella} for sentence completion, WinoGrande \cite{winoGrande} for pronoun resolution, ARC-c and ARC-e \cite{arc-ce} for grade-school science question answering, and OBQA \cite{obqa} for open-book question answering.
BoolQ evaluates yes/no question answering, represented by true and false labels. 
PIQA tests physical commonsense by asking the model to choose between two candidate solutions to each everyday question.
SIQA requires choosing among three candidate answers to questions about people's intentions, emotions, and actions in social situations. 
HellaSwag requires models to select the most plausible continuation of an event description. 
WinoGrande tests commonsense reasoning by requiring the model to fill a blank in a sentence using one of two provided candidate answers. 
ARC-e and ARC-c contain multiple-choice grade-school science questions in different difficulty levels. %The Challenging split contains questions that are difficult for retrieval-based and word-co-occurrence methods.
OpenBookQA tests the understanding of a model on the application of elementary science facts together with commonsense knowledge by choosing the right answer from four provided options.
Among all the query--answer pairs, 120 samples are reserved for validation and the remaining 170,300 pairs are used for training. The evaluation splits contain 22,419 samples in total, including $3,270$ samples for BoolQ, $1,838$ for PIQA, $1,954$ for SIQA, $10,042$ for HellaSwag, $1,267$ for WinoGrande, $2,376$ for ARC-e, $1,172$ for ARC-c, and $500$ for OpenBookQA.%\footnote{***what are the training and evaluation sizes? //revised} 

\section*{Data availability}

All the datasets used in this study are publicly available. All processed training, validation and evaluation datasets used, together with their construction scripts, are available in the HaFT project repository at \url{https://github.com/hqsiswiliam/HaFT}.

\section*{Code availability}

The codes for HaFT, data preprocessing, model training, and evaluation are available in the HaFT project repository stated above. %Instruction-following evaluation uses the IFEval implementation in LM-Eval-Harness, and commonsense reasoning evaluation follows the protocol of LLM-Adapters. For RLVR, our evaluation scripts generate responses to MATH-500 problems under the $2$-shot setting, extract and check final answers, and compute pass@$1$ from the first response to each problem. These scripts are included in the HaFT project repository.%\footnote{***what about RL evaulation? //revised} 

% \bmhead{Acknowledgements}

% This work is supported by NSFC grant 62136005.

\backmatter

%\section*{Declarations}

%Some journals require declarations to be submitted in a standardised format. Please check the Instructions for Authors of the journal to which you are submitting to see if you need to complete this section. If yes, your manuscript must contain the following sections under the heading `Declarations':

%\begin{itemize}
%\item {\bf 

\bmhead{Acknowledgements} This work was partially supported by National Key Research and Development Program of China under Grant no. 2022YFA1004102, National Natural Science Foundation of China under Grant no. 62136005, and Shenzhen fundamental research program JCYJ20250604144724032.
\bmhead{Competing interests} All the authors declare no competing interests.
%J.J., R.E., A. Pritzel, T.G., M.F., O.R., R.B., A.B., S.A.A.K., D.R. and A.W.S. have filed non-provisional patent applications 16/701,070 and PCT/EP2020/084238, and provisional patent applications 63/107,362, 63/118,917, 63/118,918, 63/118,921 and 63/118,919, each in the name of DeepMind Technologies Limited, each pending, relating to machine learning for predicting protein structures.
% \item Ethics approval and consent to participate: Not applicable
% \item Consent for publication
%\item Data availability 
\bmhead{Author contributions} Y.Z. led the research. Y.Z. and Q.Y. proposed the research direction. Y.Z. and Q.H. conceptualized the work and designed the model. Q.H. wrote the code. Q.H., Y.C., S.C., H.H., and Y.G. conducted the experiments and performed the evaluation. Y.Z., Q.H., Y.C., and S.C. wrote the original draft. Q.Y., B.W., T.K., L.T., and Y.Q.  participated in the discussions and revised the manuscript.
%\end{itemize}

%\bmhead{Supplementary information} The online version contains supplementary material.

\bibliography{HaFT}% common bib file

%\newpage

% If your article has accompanying supplementary file/s please state so here. 

% Authors reporting data from electrophoretic gels and blots should supply the full unprocessed scans for key as part of their Supplementary information. This may be requested by the editorial team/s if it is missing.

% Please refer to Journal-level guidance for any specific requirements.

\noindent
%If any of the sections are not relevant to your manuscript, please include the heading and write `Not applicable' for that section. 

% \bigskip

% Springer journals and proceedings: \url{https://www.springer.com/gp/editorial-policies}

% Nature Portfolio journals: \url{https://www.nature.com/nature-research/editorial-policies}

% \textit{Scientific Reports}: \url{https://www.nature.com/srep/journal-policies/editorial-policies}

% BMC journals: \url{https://www.biomedcentral.com/getpublished/editorial-policies}
% \end{flushleft}

\clearpage
\begin{appendices}

\section{Proof of Eq.~(\ref{eq:update_approximation_error})}
\label{sec:appendix_A}

Let $M_{k,r}$ be the rank-$r$ truncated singular value decomposition (SVD) of $M_k$, and let $E=M_k-M_{k,r}$. The squared Frobenius error of the reconstructed parameter update satisfies
\begin{align}
    \left\|\Delta W-W_{\mathrm{pre}}^{[k]}
        \odot M_{k,r}\right\|_F^2
    &= \left\|W_{\mathrm{pre}}^{[k]}\odot E\right\|_F^2 \nonumber\\
    &= \sum_{i,j} |W_{\mathrm{pre}}^{(i,j)}|^{2k}|E_{ij}|^2 \nonumber\\
    &\leq
    \left(\max_{i,j}|W_{\mathrm{pre}}^{(i,j)}|\right)^{2k}
    \|E\|_F^2\label{proof_residual_upper_bound},
\end{align}
where the first equality holds due to $\Delta W= W_{\text{pre}}^{[k]}\odot M_k$, the second equality holds due to the definition of the Frobenius norm, and the first inequality holds due to $|W_{\mathrm{pre}}^{(i,j)}|\le \max_{a,b}|W_{\mathrm{pre}}^{(a,b)}|$ and the definition of the Frobenius norm. 
Let $\sigma_1\geq\cdots\geq\sigma_n$ be the singular values of $M_k$, where $n=\min(d,m)$. The residual $E$ consists of the excluded SVD components, which gives
\begin{equation*}
\|E\|_F^2=\sum_{\ell=r+1}^{n}\sigma_\ell^2.
\end{equation*}
Substituting this equation into Eq. (\ref{proof_residual_upper_bound}) yields
\begin{equation*}
    \left\|\Delta W-W_{\mathrm{pre}}^{[k]}
        \odot M_{k,r}\right\|_F
    \leq
    \left(\max_{i,j}|W_{\mathrm{pre}}^{(i,j)}|\right)^k
    \left(\sum_{\ell=r+1}^{n}\sigma_\ell^2\right)^{1/2}.
\end{equation*}
Hence we reach the conclusion.

\section{Additional Analysis on $\Delta W$}
\label{sec:appendix_B}

% Recall that $\Delta W$ is defined as
% \begin{equation}
% \Delta W=W_{\text{post}}-W_{\text{pre}}= W_{\text{pre}}^{[k]}\odot M_k\ (2\le k\le 4),\label{post_pre_relationship}
% \end{equation}
% where $M_k\in\mathbb{R}^{d\times m}$ could have a power-law decayed spectrum. 
% Here the numerical rank of $M_k$, denoted by $r_k$, is low and satisfies $r_k\ll \min(d,m)$. 
% According to Eq. \eqref{post_pre_relationship}, it is easy to see that \(W_{\text{post}}-W_{\text{pre}}\) is an elementwise-scaled version of \(M_k\), where each entry in \(M_k\) is multiplied by the corresponding entry in \(W_{\text{pre}}^{[k]}\). In this sense, \(W_{\text{post}}\) can be viewed as a structured perturbation of \(W_{\text{pre}}\), with \(M_k\) capturing global patterns and \(W_{\text{pre}}^{[k]}\) introducing elementwise scaling. 
% When $k\ge 2$, $W_{\text{post}}$ is a nonlinear polynomial function of $W_{\text{pre}}$, which could have a greater expressive capacity than the cases that $k$ equals 0 or 1, which are linear functions. This could be one reason that $F(\Delta W,k)$ $(k\ge 2)$ exhibits a low-numerical-rank structure but $F(\Delta W,1)$ still has a higher numerical rank. 

\begin{figure}[H]
%\vskip -0.5in
\centering
\includegraphics[width=\linewidth]{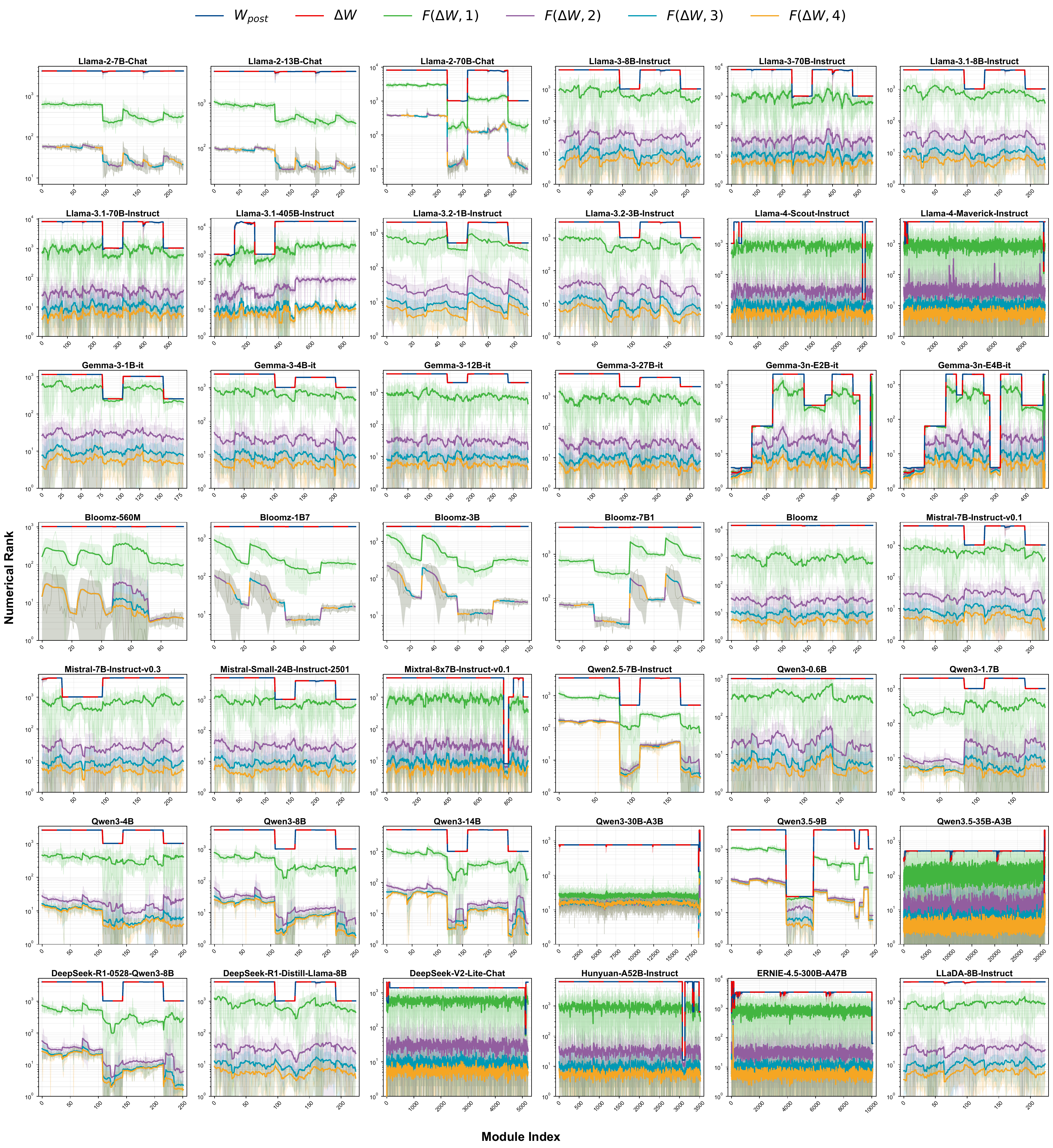}
\caption{\textbf{Analysis of Numerical Ranks in Different Modules of LLMs.} 
It shows comparisons of numerical ranks of $ W_{\text{post}}$, $ \Delta W $, and $F(\Delta W,k)$ ($ k = 1, 2, 3, 4 $) for different modules in all LLMs. In each figure, the horizontal axis groups modules of the same type from different layers together, and the ordering of types of modules for the horizontal axis of each LLM is shown in Table~\ref{tab:module-order-fig1-fig2}.
For some curves (e.g., $W_{\text{post}}$ and $\Delta W$) which almost overlap everywhere, we use a curve with multiple colors to represent them. 
To improve visual clarity, we applied a centered moving average with a window size of 15 to all curves. Smoothing was performed independently within each module type to prevent values from different module types from being mixed at module boundaries. The faint lines show the original measurements, while the thicker lines show the smoothed trends. The shaded regions indicate $\pm 1$ local standard deviation around the smoothed curves, computed within each window. 
}
\label{fig:rank_analysis}
\end{figure}

The rank of $\Delta W$ could be upper-bounded as 
\begin{equation}
\operatorname{rank}(\Delta W)
=\text{rank}(W_{\text{pre}}^{[k]}\odot M_k) \le \text{rank}(M_k)\text{rank}(W_{\text{pre}}^{[k]})
\le \operatorname{rank}(M_k) \binom{\operatorname{rank}(W_{\text{pre}}) + k - 1}{k}, \label{eq_Delta_W_rank_bound}
\end{equation}
where $\operatorname{rank}(\cdot)$ denotes the rank of a matrix and $\binom{n_1}{n_2}$ $=\frac{n_1!}{n_2!(n_1-n_2)!}$ 
for two integers $n_1$ and $n_2$ ($n_1\ge n_2$) denotes a binomial coefficient with $!$ denoting the factorial operation. In Eq. (\ref{eq_Delta_W_rank_bound}), the first and second inequalities hold due to properties of Hadamard product~\cite{Hadamard_product}. 
Based on the definition of the numerical rank, it is easy to see that $\operatorname{rank}(M_k)$ is no smaller than the numerical rank $r_k$. %since the rank of a matrix is lower-bounded by its numerical rank. 
Since $W_{\text{pre}}$ is usually full rank, the upper-bound of $\operatorname{rank}(\Delta W)$ can be very large. Empirically, $\Delta W$ exhibits a high numerical rank, as shown in Fig.~\ref{fig:rank_analysis}. Hence, the power-law decayed spectrum of $\Delta W$ under the Hadamard division could still preserve its high-numerical-rank property. 
%Hence, \(\text{rank}(W_{\text{post}}-W_{pre})\) depends on both \(r_k\) and the structure of \(W_{\text{pre}}\) as well as \(W_{\text{pre}}^{[k]}\). 

%When some entry in $W_{\text{pre}}$ becomes zero or close to zero, the corresponding entry in $W_{\text{post}}$ could be close to zero. In this case, the support (the set of non-zero entries) of \(W_{\text{pre}}\) could be a subset of the support of \(W_{\text{post}}\). 
%if two matrices A and B satisfy B-A equals A*A*M where * denotes elementwise product between two matrices and M is a low-rank matrix with rank r, please infer the relationship among A and B.

The Frobenius norm of the parameter update $\Delta W$ could be upper-bounded as
\begin{align*}
\|\Delta W\|_F=&\sqrt{\sum_{i,j}(\Delta W^{(i,j)})^2}
=\sqrt{\sum_{i,j}(W_{\text{pre}}^{(i,j)})^{2k}(M_k^{(i,j)})^2}\\
\le& (\max_{i,j}|W_{\text{pre}}^{(i,j)}|)^k\sqrt{\sum_{i,j}(M_k^{(i,j)})^2}
=(\max_{i,j}|W_{\text{pre}}^{(i,j)}|)^k \|M_k\|_F,
\end{align*}
where $\Delta W^{(i,j)}$ and $W_{\text{pre}}^{(i,j)}$ denote the $(i,j)$-th entry of $\Delta W$ and $W_{\text{pre}}$, respectively, the first and third equalities hold due to the definition of the Frobenius norm, the second equality holds due to Eq.~(\ref{post_pre_relationship}), and the inequality holds due to $|W_{\text{pre}}^{(i,j)}|\le\max_{a,b}|W_{\text{pre}}^{(a,b)}|$ for any $i$ and $j$. 
Here $\|M_k\|_F$ can be approximated as
\begin{align*}
\|M_k\|_F^2=&\operatorname{tr}(M_k^TM_k)=\sum_{i=1}^n \sigma_i^2\approx c^2\sum_{i=1}^n i^{-2\alpha}\approx c^2\int_{i=1}^n x^{-2\alpha}dx
=\begin{cases}
\frac{c^2(n^{1-2\alpha} - 1)}{1-2\alpha} & \text{if }\alpha \neq \frac{1}{2} \\
c^2\ln n & \text{if }\alpha=\frac{1}{2}
\end{cases},
\end{align*}
where the first equality holds due to the property of the Frobenius norm and the second equality holds due to the property of singular value decomposition. 
Hence, the Frobenius norm of the parameter update of post-trained LLMs over the corresponding pre-trained LLMs is bounded by parameters of pre-trained LLMs and the Frobenius norm of $M_k$ that relies on $c$, $\alpha$, and $n$. 

% We first quote two properties of the Hadamard product~\citep{Hadamard_product}.

% \begin{theorem}
% \label{theorem_Hadamard_product_rank}
% For two matrices $C$ and $D$ of the same size, we have
% \begin{equation*}
% \operatorname{rank}(C\odot D)\le \operatorname{rank}(C)\operatorname{rank}(D).
% \end{equation*}
% \end{theorem}

% \begin{theorem}
% \label{theorem_Hadamard_power_rank}
% For a matrix $C$, we have
% \begin{equation*}
% \operatorname{rank}(C^{[k]})\le  \binom{\operatorname{rank}(C) + k - 1}{k}.
% \end{equation*}
% \end{theorem}

% Based on Theorems \ref{theorem_Hadamard_product_rank} and \ref{theorem_Hadamard_power_rank}, we can upper-bound $\operatorname{rank}(\Delta W)$ 
% %Eq.~(\ref{eq_Delta_W_rank_bound}) 
% as
% \begin{align*}
% \operatorname{rank}(\Delta W)=&\operatorname{rank}(W_{\text{pre}}^{[k]}\odot M_k) \\
% \le &\operatorname{rank}(M_k)\operatorname{rank}(W_{\text{pre}}^{[k]})\quad (\text{due to Theorem \ref{theorem_Hadamard_product_rank}})\\
% \le &\operatorname{rank}(M_k) \binom{\operatorname{rank}(W_{\text{pre}}) + k - 1}{k}.\quad (\text{due to Theorem \ref{theorem_Hadamard_power_rank}})
% \end{align*}
%Using Stirling’s Approximation: for a large \( n \), \( n! \approx \sqrt{2\pi n} \left( \frac{n}{e} \right)^n \).

To better understand Eq.~\eqref{post_pre_relationship}, we analyze it from the perspective of the optimization process in the post-training stage, which typically uses the stochastic gradient descent technique or its variants. In the optimization process of the post-training stage, $W_{\text{pre}}$ is treated as the initial value of the model parameters and $W_{\text{post}}$ is the final value of the model parameters. Then we have 
%\begin{equation}
$W_{\text{post}}-W_{\text{pre}}=\sum_{t=1}^T h_t(\{G_i\}_{i=1}^t)$, %\label{post_pre_opt_relation}
%\end{equation} 
where $T$ denotes the total number of optimization steps, $G_i$ denotes the update direction (e.g., the gradient) in the $i$-th optimization step, and $h_t(\cdot)$ denotes a transformation function of one or more update directions to obtain the parameter update in the $t$-th optimization step, depending on the optimizer used (e.g., Adam~\cite{adam}). For example, when the optimizer is the vanilla stochastic gradient descent method, we have $h_t(\{G_i\}_{i=1}^t)=-\lambda_t G_t$, where $\lambda_t$ denotes a step-specific learning rate in the $t$-th optimization step. 
When the optimizer is the Adam method where for simplicity the bias-correction terms and the numerical-stability term in the Adam update are omitted, we have $h_t(\{G_i\}_{i=1}^t)=-\lambda C_t\oslash \sqrt{D_t}$, where $C_t$ and $D_t$ satisfy recursive equations $C_t=\beta_1 C_{t-1}+(1-\beta_1)G_t$ and $D_t=\beta_2 D_{t-1}+(1-\beta_2)G_t^{[2]}$ with $C_0$ and $D_0$ being zero matrices, $\sqrt{\cdot}$ denotes the elementwise square root, $\lambda$, $\beta_1$, $\beta_2$ are hyperparameters to be set by users, and $G_t^{[2]}$ denotes the elementwise square of $G_t$. 
By comparing with Eq.~\eqref{post_pre_relationship},  %with Eq.~\eqref{post_pre_opt_relation}, 
we can have 
$M_k=\sum_{t=1}^T h_t(\{G_i\}_{i=1}^t)\oslash W_{\text{pre}}^{[k]}$.
Hence, the update directions $\{G_i\}_{i=1}^T$ in the optimization process satisfy that $\sum_{t=1}^T h_t(\{G_i\}_{i=1}^t)\oslash W_{\text{pre}}^{[k]}$ has a power-law decayed spectrum.

%\newpage

\section*{Supplementary Figures and Table}

\begin{figure}[H]
%\vskip -0.3in
    \centering
    \includegraphics[width=\linewidth]{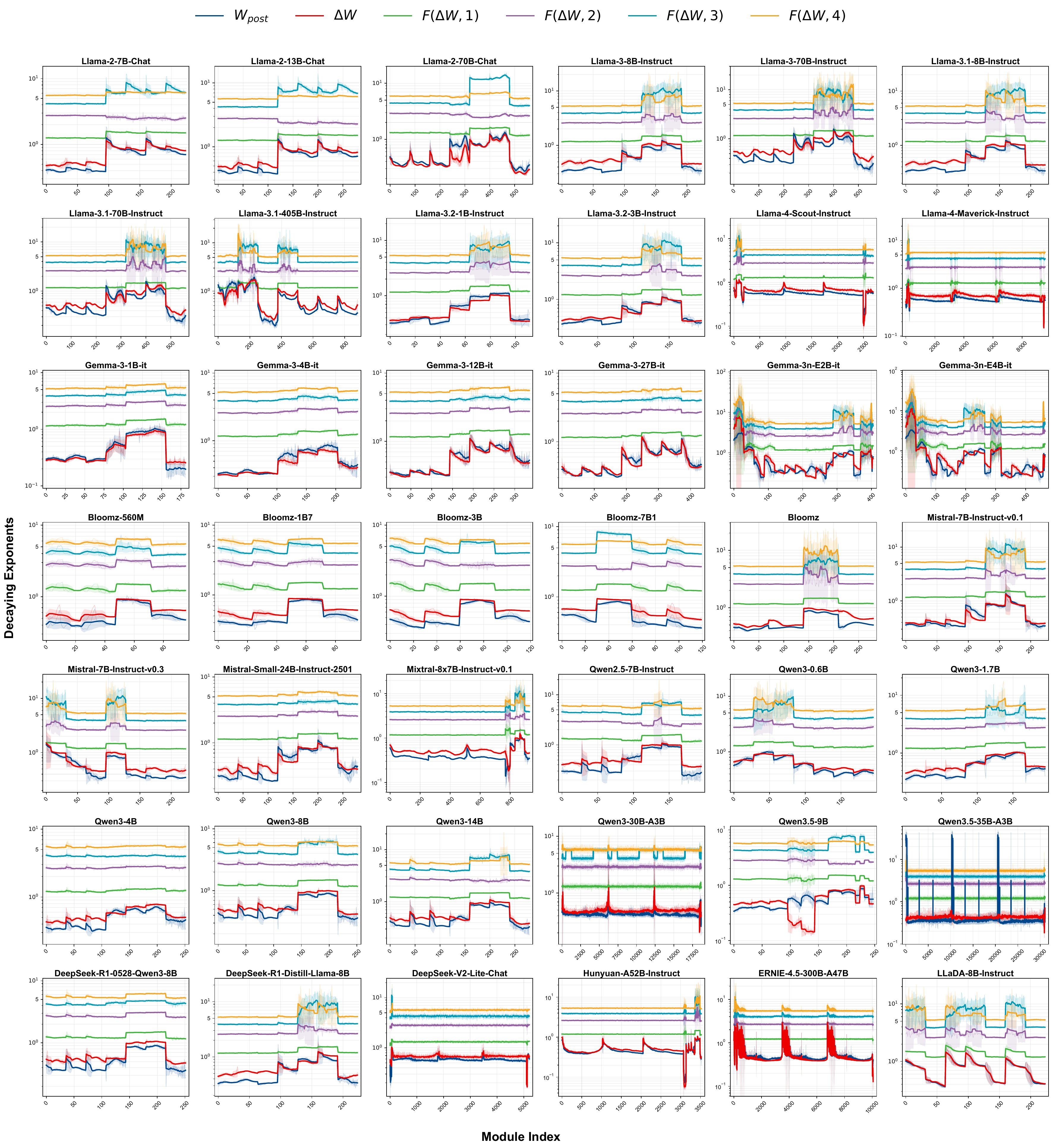}
\caption{\textbf{Analysis of Estimated Decaying Exponents in Different Modules of LLMs.} It shows comparisons of estimated decaying exponents of $ W_{\text{post}}$, $ \Delta W $, and $F(\Delta W,k)$ ($ k = 1, 2, 3, 4 $) for all modules in all LLMs. In each figure, the horizontal axis groups modules of the same type from different layers together, and the ordering of types of modules for the horizontal axis of each LLM is shown in Table~\ref{tab:module-order-fig1-fig2}. 
To improve visual clarity, we applied a centered moving average with a window size of 15 to all curves. Smoothing was performed independently within each module type to prevent values from different module types from being mixed at module boundaries. The faint lines show the original measurements, while the thicker lines show the smoothed trends. The shaded regions indicate $\pm 1$ local standard deviation around the smoothed curves, computed within each window.
}
\label{fig:alpha_analysis}
\end{figure}

\begin{figure}[H]
\vskip -0.8in
\centering
\includegraphics[width=\linewidth]{all_spectra_grid_11cols_ylabel_S_2.png}
\caption{\textbf{Spectrum of $AB^T$ Learned by HaFT with $k=2$.} 
Each subfigure shows the singular-value spectrum of $AB^T$ learned by HaFT with $k=2$ on commonsense reasoning tasks for one module in Llama-3.1-8B. Both axes in each subfigure are on a logarithmic scale. The horizontal axis shows the indices of singular values sorted in descending order, while the vertical axis shows the corresponding singular values. Most subfigures exhibit approximately linear trends on the log-log scale in the axes, suggesting that the spectra of $AB^T$ learned by HaFT with $k=2$ approximately follow a power-law decay.
%It shows the spectrum of $AB^T$ learned by the HaFT method with $k=2$ for all modules in Llama-3.1-8B on commonsense reasoning tasks. The horizontal axis, which is on a logarithmic scale, shows the indices of singular values sorted in descending order. The vertical axis, which is also on a logarithmic scale, shows the value of singular values. Most subfigures exhibit approximately linear trends on the log-log scale, implying that the spectra of $AB^T$ learned by HaFT with $k=2$ approximately exhibit power-law decaying.
}
\label{fig:appendixb_2}
\end{figure}

\begin{figure}[H]
\vskip -0.8in
\centering
\includegraphics[width=\linewidth]{all_spectra_grid_11cols_ylabel_S_3.png}
\caption{\textbf{Spectrum of $AB^T$ Learned by HaFT with $k=3$.}
Each subfigure shows the singular-value spectrum of $AB^T$ learned by HaFT with $k=3$ on commonsense reasoning tasks for one module in Llama-3.1-8B. Both axes in each subfigure are on a logarithmic scale. The horizontal axis shows the indices of singular values sorted in descending order, while the vertical axis shows the corresponding singular values. Most subfigures exhibit approximately linear trends on the log-log scale in the axes, suggesting that the spectra of $AB^T$ learned by HaFT with $k=3$ approximately follow a power-law decay.
% It shows the spectrum of $AB^T$ learned by the HaFT method with $k=3$ for all modules in Llama-3.1-8B on commonsense reasoning tasks. The horizontal axis, which is on a logarithmic scale, shows the indices of singular values sorted in descending order. The vertical axis, which is also on a logarithmic scale, shows the value of singular values. Most subfigures exhibit approximately linear trends on the log-log scale, implying that the spectra of $AB^T$ learned by HaFT with $k=3$ approximately exhibit power-law decaying.
}
\label{fig:appendixb_3}
\end{figure}

\begin{figure}[H]
\vskip -0.8in
\centering
\includegraphics[width=\linewidth]{all_spectra_grid_11cols_ylabel_S_4.png}
\caption{\textbf{Spectrum of $AB^T$ Learned by HaFT with $k=4$.} 
Each subfigure shows the singular-value spectrum of $AB^T$ learned by HaFT with $k=4$ on commonsense reasoning tasks for one module in Llama-3.1-8B. Both axes in each subfigure are on a logarithmic scale. The horizontal axis shows the indices of singular values sorted in descending order, while the vertical axis shows the corresponding singular values. Most subfigures exhibit approximately linear trends on the log-log scale in the axes, suggesting that the spectra of $AB^T$ learned by HaFT with $k=4$ approximately follow a power-law decay.
% It shows the spectrum of $AB^T$ learned by the HaFT method with $k=4$ for all modules in Llama-3.1-8B on commonsense reasoning tasks. The horizontal axis, which is on a logarithmic scale, shows the indices of singular values sorted in descending order. The vertical axis, which is also on a logarithmic scale, shows the value of singular values. Most subfigures exhibit approximately linear trends on the log-log scale, implying that the spectra of $AB^T$ learned by HaFT with $k=4$ approximately exhibit power-law decaying.
}
\label{fig:appendixb_4}
\end{figure}

\begin{table}[!pthb]
\vskip -0.1in
\centering
\footnotesize
\renewcommand{\arraystretch}{0.95}
\setlength{\tabcolsep}{4pt}
\thickmuskip=2mu
\captionsetup{font=footnotesize,skip=6pt}
\begin{tabular}{@{}ll@{}}
\toprule
LLM & Ordering of Modules \\
\midrule

Llama-2-7B-Chat
& $D\rightarrow G\rightarrow U\rightarrow K\rightarrow O\rightarrow Q\rightarrow V$ \\

Llama-2-13B-Chat
& $D\rightarrow G\rightarrow U\rightarrow K\rightarrow O\rightarrow Q\rightarrow V$ \\

Llama-2-70B-Chat
& $D\rightarrow G\rightarrow U\rightarrow K\rightarrow O\rightarrow Q\rightarrow V$ \\

Llama-3-8B-Instruct
& $D\rightarrow G\rightarrow U\rightarrow K\rightarrow O\rightarrow Q\rightarrow V$ \\

Llama-3-70B-Instruct
& $D\rightarrow G\rightarrow U\rightarrow K\rightarrow O\rightarrow Q\rightarrow V$ \\

Llama-3.1-8B-Instruct
& $D\rightarrow G\rightarrow U\rightarrow K\rightarrow O\rightarrow Q\rightarrow V$ \\

Llama-3.1-70B-Instruct
& $D\rightarrow G\rightarrow U\rightarrow K\rightarrow O\rightarrow Q\rightarrow V$ \\

Llama-3.1-405B-Instruct
& $K\rightarrow Q\rightarrow V\rightarrow O$ \\

Llama-3.2-1B-Instruct
& $D\rightarrow G\rightarrow U\rightarrow K\rightarrow O\rightarrow Q\rightarrow V$ \\

Llama-3.2-3B-Instruct
& $D\rightarrow G\rightarrow U\rightarrow K\rightarrow O\rightarrow Q\rightarrow V$ \\

Llama-4-Scout-Instruct
& $K\to O\to Q\to V\to E_D\to E_G\to E_U
\to R\to S_D\to S_G\to S_U$ \\

Llama-4-Maverick-Instruct
& $D\to G\to U\to K\to O\to Q\to V
\to E_D\to E_G\to E_U\to R\to S_D\to S_G\to S_U$ \\

% Llama-4-Scout-Instruct
% & $K\rightarrow O\rightarrow Q\rightarrow V
% \rightarrow E_D\rightarrow R
% \rightarrow S_D\rightarrow S_G\rightarrow S_U$ \\

% Llama-4-Maverick-Instruct
% & $D\rightarrow G\rightarrow U
% \rightarrow K\rightarrow O\rightarrow Q\rightarrow V
% \rightarrow R\rightarrow S_D\rightarrow S_G\rightarrow S_U$ \\

\midrule

Gemma-3-1B-it
& $D\rightarrow G\rightarrow U\rightarrow K\rightarrow O\rightarrow Q\rightarrow V$ \\

Gemma-3-4B-it
& $D\rightarrow G\rightarrow U\rightarrow K\rightarrow O\rightarrow Q\rightarrow V$ \\

Gemma-3-12B-it
& $D\rightarrow G\rightarrow U\rightarrow K\rightarrow O\rightarrow Q\rightarrow V$ \\

Gemma-3-27B-it
& $D\rightarrow G\rightarrow U\rightarrow K\rightarrow O\rightarrow Q\rightarrow V$ \\

Gemma-3n-E2B-it
& $C\rightarrow P_c\rightarrow L_L\rightarrow L_R
\rightarrow D\rightarrow G\rightarrow U
\rightarrow I_g\rightarrow P_{\ell}
\rightarrow K\rightarrow O\rightarrow Q\rightarrow V
\rightarrow R_m\rightarrow A_0\rightarrow A_1\rightarrow A_2\rightarrow P_m$ \\

Gemma-3n-E4B-it
& $C\rightarrow P_c\rightarrow L_L\rightarrow L_R
\rightarrow G\rightarrow K\rightarrow O\rightarrow Q\rightarrow V
\rightarrow R_m\rightarrow D\rightarrow U
\rightarrow I_g\rightarrow P_{\ell}
\rightarrow A_0\rightarrow A_1\rightarrow A_2\rightarrow P_m$ \\

\midrule

Bloomz-560M
& $D\rightarrow U\rightarrow O\rightarrow QKV$ \\

Bloomz-1B7
& $D\rightarrow U\rightarrow O\rightarrow QKV$ \\

Bloomz-3B
& $D\rightarrow U\rightarrow O\rightarrow QKV$ \\

Bloomz-7B1
& $QKV\rightarrow O\rightarrow U\rightarrow D$ \\

Bloomz
& $D\rightarrow U\rightarrow O\rightarrow QKV$ \\

\midrule

Mistral-7B-Instruct-v0.1
& $D\rightarrow G\rightarrow U\rightarrow K\rightarrow O\rightarrow Q\rightarrow V$ \\

Mistral-7B-Instruct-v0.3
& $Q\rightarrow K\rightarrow V\rightarrow O\rightarrow G\rightarrow U\rightarrow D$ \\

Mistral-Small-24B-Instruct-2501
& $D\rightarrow G\rightarrow U\rightarrow K\rightarrow O\rightarrow Q\rightarrow V$ \\

Mixtral-8x7B-Instruct-v0.1
& $E_G\rightarrow E_D\rightarrow E_U
\rightarrow R\rightarrow K\rightarrow O\rightarrow Q\rightarrow V$ \\

\midrule

Qwen2.5-7B-Instruct
& $D\rightarrow G\rightarrow U\rightarrow K\rightarrow O\rightarrow Q\rightarrow V$ \\

Qwen3-0.6B
& $Q\rightarrow K\rightarrow V\rightarrow O\rightarrow G\rightarrow U\rightarrow D$ \\

Qwen3-1.7B
& $D\rightarrow G\rightarrow U\rightarrow K\rightarrow O\rightarrow Q\rightarrow V$ \\

Qwen3-4B
& $D\rightarrow G\rightarrow U\rightarrow K\rightarrow O\rightarrow Q\rightarrow V$ \\

Qwen3-8B
& $D\rightarrow G\rightarrow U\rightarrow K\rightarrow O\rightarrow Q\rightarrow V$ \\

Qwen3-14B
& $D\rightarrow G\rightarrow U\rightarrow K\rightarrow O\rightarrow Q\rightarrow V$ \\

Qwen3-30B-A3B
& $E_D\rightarrow E_G\rightarrow E_U
\rightarrow R\rightarrow K\rightarrow O\rightarrow Q\rightarrow V$ \\

Qwen3.5-9B & $D \rightarrow  G \rightarrow  U \rightarrow  P_a\rightarrow P_b\rightarrow QKV\rightarrow Z\rightarrow O_{\mathrm{GDN}}
%\underbrace{P_a\rightarrow P_b\rightarrow QKV\rightarrow Z\rightarrow O}_{\mathrm{GDN}}
 \rightarrow  K \rightarrow  O \rightarrow  Q \rightarrow  V$ \\

Qwen3.5-35B-A3B & $E_D\,\rightarrow\allowbreak\,E_G\,\rightarrow\allowbreak\,E_U\,\rightarrow\allowbreak\,S_D\,\rightarrow\allowbreak\,S_G\,\rightarrow\allowbreak\,S_U\,\rightarrow\allowbreak\,R\,\rightarrow\allowbreak\,R_s\,\rightarrow\allowbreak\,P_a\rightarrow P_b\rightarrow QKV\rightarrow Z\rightarrow O_{\mathrm{GDN}}\,\rightarrow\allowbreak\,K\,$ \\
& $\rightarrow\allowbreak\,O\,\rightarrow\allowbreak\,Q\,\rightarrow\allowbreak\,V$\\
\midrule

DeepSeek-R1-0528-Qwen3-8B
& $D\rightarrow G\rightarrow U\rightarrow K\rightarrow O\rightarrow Q\rightarrow V$ \\

DeepSeek-R1-Distill-Llama-8B
& $D\rightarrow G\rightarrow U\rightarrow K\rightarrow O\rightarrow Q\rightarrow V$ \\

DeepSeek-V2-Lite-Chat
& $D\rightarrow G\rightarrow U
\rightarrow KV_a\rightarrow KV_b\rightarrow O\rightarrow Q
\rightarrow E_D\rightarrow E_G\rightarrow E_U
\rightarrow R\rightarrow S_D\rightarrow S_G\rightarrow S_U$ \\

\midrule

Hunyuan-A52B-Instruct
& $E_D\rightarrow E_G\rightarrow E_U
\rightarrow R\rightarrow S_D\rightarrow S_G\rightarrow S_U
\rightarrow K\rightarrow O\rightarrow Q\rightarrow V$ \\

ERNIE-4.5-300B-A47B
& $D\rightarrow G\rightarrow U
\rightarrow K\rightarrow O\rightarrow Q\rightarrow V
\rightarrow E_D\rightarrow E_G\rightarrow E_U\rightarrow R$ \\

\midrule

LLaDA-8B-Instruct
& $O\rightarrow D\rightarrow K\rightarrow Q
\rightarrow G\rightarrow V\rightarrow U$ \\

% \hline
%\end{tabularx}%
% }

\bottomrule
\end{tabular}

\caption{\textbf{Ordering of Module Types along Horizontal Axes in Figs.~\ref{fig:rank_analysis} and \ref{fig:alpha_analysis}.} It shows the ordering of module types along the horizontal axes in Figs.~\ref{fig:rank_analysis} and \ref{fig:alpha_analysis}, 
%Repeated expert instances and equivalent naming aliases are represented by the same symbol.
where arrows indicate the plotting order of module types in Figs.~\ref{fig:rank_analysis} and \ref{fig:alpha_analysis}. %The two figures may retain different weight-matrix lists. 
$Q$, $K$, $V$, $O$, $D$, $G$, and $U$ denote the query, key, value, output, down, gate and up projection modules in the Transformer layer, respectively. 
% $QKV$ denotes the fused query--key--value projection. $M$ denotes a multimodal projection.
$A_i$ ($i=0,1,2$) denote the global AltUp projections, and $P_m$ denotes the model-level projection used to construct a separate input vector for each decoder layer.
$R$ denotes the router in a MoE layer. $E_D$, $E_G$, and $E_U$ denote the down, gate, and up projections of routed experts, whereas $S_D$, $S_G$, and $S_U$ denote the corresponding projections of shared experts.
For Qwen3.5-series LLMs, $P_a$, $P_b$, $QKV$, $Z$ and $O_{\mathrm{GDN}}$ belong to the Gated DeltaNet (GDN) block, and $O_{\mathrm{GDN}}$ denotes its output projection.
$P_a$ and $P_b$ denote the projections generating the decay and update coefficients, respectively.
$Z$ denotes the output-gate projection.
$R_s$ denotes the gate weighting the shared-expert output.
For Gemma-series LLMs, $C$ and $P_c$ denote the linear layers computing the AltUp correction and prediction coefficients, respectively. $L_L$ and $L_R$ denote the left and right linear projections in the LAUREL block, respectively.
$I_g$, $P_{\ell}$, and $R_m$ denote the per-layer input gate, per-layer projection, and AltUp modality router, respectively. For DeepSeek-series LLMs, $KV_a$ denotes the projection producing the compressed key--value representation and the key component used for rotary positional embeddings. $KV_b$ denotes the projection expanding the compressed representation into keys and values.
}
\label{tab:module-order-fig1-fig2}
\end{table}

\end{appendices}

\end{document}